\documentclass[10pt]{article}
\usepackage[margin=1in]{geometry}
\usepackage{amsmath,amssymb,amsfonts}
\usepackage[authoryear,round]{natbib}
\usepackage{graphicx}
\usepackage{enumitem}
\usepackage[makeroom]{cancel}
\usepackage[ruled,linesnumbered]{algorithm2e}
\usepackage{subcaption}
\usepackage{booktabs,multirow,tabularx,array}
\usepackage{float}
\usepackage{placeins} 

\usepackage{microtype}
\usepackage[
    colorlinks=false,
    pdfborder={0 0 1},
    citebordercolor={0 1 0}
]{hyperref}

\newcolumntype{L}{>{\raggedright\arraybackslash}X}

\title{Generative Clustering of Irregularly Sampled Time Series with Latent ODEs}

\author{%
    Chao Han$^{1,\dagger}$,
    Stefanos Ioannou$^{2,\dagger}$,
    Felix Breach$^{2}$,\\
    Zoe Kourtzi$^{2}$,
    Eleni Vasilaki$^{1}$\\[1em]
    {\small $^{1}$School of Computer Science,
    The University of Sheffield, UK}\\
    {\small $^{2}$Department of Psychology, University of Cambridge, Cambridge, UK}\\[0.5em]
    {\small $^{\dagger}$Equal contribution}\\[0.5em]
    {\small\texttt{e.vasilaki@sheffield.ac.uk}}
}
\date{}

\begin{document}

\maketitle

\begin{abstract}
Clustering irregularly sampled time series is challenging due to sparse, noisy, and variable-length observations. We propose Latent Ordinary Differential Equation with Gaussian Mixture (L-ODE-GM), a generative framework that integrates continuous-time latent dynamics with a Gaussian-mixture prior for joint trajectory clustering and reconstruction. We evaluate L-ODE-GM on synthetic toy trajectories, MuJoCo locomotion dynamics, and real-world speech sequences across clustering, interpolation, and extrapolation tasks. Experimental results demonstrate improved clustering and reconstruction performance over recurrent and post-hoc clustering baselines, particularly under irregular temporal sampling. We also investigate different encoder--decoder architectures and robustness to varying sampling irregularity, observation noise, and limited observation contexts. We further demonstrate the effectiveness of cross-fold clustering stability for unsupervised cluster-number selection, providing a practical means of identifying reproducible cluster structures without ground-truth labels.
\end{abstract}

\section{Introduction}
\label{sec:introduction}

Time-series clustering aims to identify groups of trajectories with similar temporal patterns without predefined class labels. It is widely applied in areas such as healthcare, human activity recognition, and dynamical systems analysis \citep{aghabozorgi2015time}. Unlike clustering static data, time-series clustering must account for temporal dependencies, varying sequence lengths, and irregular observation times. Sparse and noisy measurements further complicate this task, motivating representations that capture the underlying temporal dynamics.

Traditional approaches often rely on similarity measures, such as dynamic time warping (DTW) \citep{petitjean2011global} and shape-based distances \citep{paparrizos2015kshape}. More recently, deep learning methods have enabled clustering in learned latent spaces. Deep Temporal Clustering (DTC) \citep{madiraju2018deep} and Deep Temporal Clustering Representation (DTCR) \citep{ma2019learning} combine temporal representation learning with clustering objectives, while Variational Deep Embedding (VaDE) \citep{jiang2016variational} introduces a Gaussian-mixture prior for joint representation learning and probabilistic clustering. However, these methods do not explicitly model continuous-time latent dynamics. Addressing irregular sampling more directly, VISTA-SSM \citep{brindle2025vista} clusters multivariate trajectories using mixtures of linear-Gaussian state-space models.

Neural ordinary differential equations (ODEs) \citep{chen2018neural} provide a flexible framework for modelling nonlinear continuous-time dynamics. Latent ODEs \citep{Rubanova2019-yd} combine neural ODEs with variational inference to model irregularly sampled trajectories, while related approaches such as GRU-ODE-Bayes \citep{debrouwer2019gru} and neural controlled differential equations \citep{kidger2020neural} also address irregular observations. Neural differential equations have further been applied to dynamics learning in model-based reinforcement learning \citep{han2026neural}, and dynamical VAEs to learning hidden causal dynamics under partial observability \citep{han2024dynamical}. However, the standard latent ODE typically employs a unimodal Gaussian prior over its initial latent state and does not explicitly model trajectory-level clustering.  More flexible
and learnable priors, such as mixture-based priors, have been explored in VAEs to improve latent representations and mitigate
over-regularization \citep{tomczak2018vae}.

In this work, we introduce \textbf{Latent ODE with Gaussian Mixture (L-ODE-GM)}, a continuous-time generative framework for joint trajectory reconstruction and clustering. The model introduces a Gaussian-mixture prior over the initial latent state, with each mixture component representing a trajectory cluster, while a shared neural ODE captures nonlinear latent dynamics. We derive a variational lower bound (VLB) that enables joint optimization of the encoder, decoder, and Gaussian-mixture parameters. By incorporating clustering into the generative model rather than applying it to independently learned embeddings, L-ODE-GM provides a unified approach to trajectory clustering, interpolation, and extrapolation.

To evaluate the framework, we compare continuous-time and recurrent encoder--decoder architectures, examine the benefits of joint fine-tuning over reconstruction-only training and post-hoc clustering, and investigate performance under varying observation conditions. In addition, motivated by stability-based clustering methods \citep{benhur2002stability,lange2004stability}, we investigate unsupervised cluster-number selection by measuring the agreement between independently trained models on a common validation set. This provides a complementary evaluation of cluster reproducibility without relying on ground-truth labels.

\section{Background}
\label{sec:background}

\paragraph{Neural ordinary differential equation (ODE).}
Neural ODEs \citep{chen2018neural} model continuous-time dynamical systems by parameterizing their vector fields with neural networks \citep{kidger2022neural}. The evolution of a state $x_t$ is described by
\begin{align}
    \label{eq:neural_ode}
    \frac{\mathrm{d}x_t}{\mathrm{d}t}
    = f_\theta(x_t,t),
    \quad \text{where} \quad x_{t_0}=x_0,
\end{align}
where $f_\theta$ is a neural network parameterized by $\theta$, and $x_0$ is the initial state at time $t_0$. Given $x_0$ and a sequence of timestamps $t_{0:T}$, the trajectory is obtained using a numerical ODE solver:
\begin{align}
    \label{eq:ode_solve}
    x_{0:T}
    = \mathrm{ODEsolve}(f_\theta,x_0,t_{0:T}).
\end{align}
This formulation allows the state to evolve continuously and be evaluated at arbitrary timestamps, without requiring a fixed temporal discretization.

\paragraph{Latent ODE.}
A latent ODE \citep{Rubanova2019-yd} combines neural ODEs with the variational autoencoder (VAE) framework \citep{kingma2013auto} to model temporal dynamics in a continuous latent space. Given an observed trajectory $x_{0:T}$ at timestamps $t_{0:T}$, the model is formulated as
\begin{align}
    \label{eq:latent_ode_solve}
    z_0 &\sim q_\phi(z_0 \mid x_{0:T}), \notag\\
    z_{0:T} &= \mathrm{ODEsolve}(f_\theta,z_0,t_{0:T}),\\
    x_t &\sim p_\theta(x_t \mid z_t),
    \quad t=0,\dots,T. \notag
\end{align}
The encoder $q_\phi$ infers a distribution over the initial latent state $z_0$ from the observed trajectory. A neural ODE then evolves $z_0$ into a continuous latent trajectory, while an emission model $p_\theta(x_t\mid z_t)$ maps each latent state to the observation space. This generative formulation accommodates variable-length and irregularly sampled sequences, with predictions obtained by evaluating the latent dynamics at the required timestamps.

\section{Methodology}
\label{sec:methodology}

We formulate L-ODE-GM as a probabilistic generative model and develop a variational inference framework for joint learning of latent dynamics and trajectory-level clustering. We first specify the modelling assumptions, then derive the variational lower bound (VLB), and finally describe the training procedure and learning tasks.

\subsection{Modelling assumptions}
\label{subsec:assumption}

We consider a dataset $\mathcal{D}$ of $N$ independently and identically distributed (i.i.d.) trajectories, each observed at potentially irregular timestamps:
\begin{align}
    \mathcal{D} = \{(t_{0:T_n}^{(n)}, x_{0:T_n}^{(n)})\}_{n=1}^{N},
\end{align}
where $x_{0:T_n}^{(n)} \in \mathbb{R}^{(T_n+1)\times D}$ denotes the $n$-th trajectory with $T_n+1$ observations and $D$ features. For notational simplicity, we omit the trajectory index $n$ and denote a generic trajectory by $x_{0:T_x}$.

We introduce an initial latent state $z_0 \in \mathbb{R}^d$ that summarizes the entire observed trajectory, together with a trajectory-level cluster label $c \in \{1,\dots,K\}$. We assume that, given $z_0$, the observed trajectory $x_{0:T_x}$ provides no additional information about the cluster label $c$. Formally, we impose the conditional-independence relation:
\begin{align}
    p(c\mid x_{0:T_x},z_0) = p(c\mid z_0).
\end{align}
This implies that the latent dynamics and observation emission function are shared across clusters, since $p(x_{0:T_x}\mid c,z_0)=p(x_{0:T_x}\mid z_0)$.

The \textit{joint generative distribution} can therefore be factorized as
\begin{align}
    \label{eq:joint_decom}
    p(x_{0:T_x},z_0,c) = p(x_{0:T_x}\mid z_0)\,p(z_0\mid c)\,p(c),
\end{align}
where $p(c)=\mathrm{Cat}(c;\pi_1,\dots,\pi_K)$ is a categorical prior over $K$ clusters, with $\sum_{c=1}^{K}\pi_c=1$. The cluster-conditional prior $p(z_0\mid c)=\mathcal{N}(z_0;\mu_{z_0}(c),\mathrm{diag}(\sigma_{z_0}^2(c)))$ is a diagonal-covariance Gaussian. The likelihood $p(x_{0:T_x}\mid z_0)$ is defined by a cluster-independent decoder comprising a latent ODE and an observation emission function.

Similarly, the \textit{posterior distribution} can be factorized as
\begin{align}
    \label{eq:posterior_decom}
    p(z_0,c\mid x_{0:T_x}) = p(c\mid z_0)\,p(z_0\mid x_{0:T_x}),
\end{align}
where $p(c\mid z_0)$ is the cluster responsibility, representing the posterior probability that $z_0$ belongs to cluster $c$. We define $p(z_0 \mid x_{0:T_x}) =  \mathcal{N}(z_0; \mu_{z_0}(x_{0:T_x}), \text{diag}(\sigma_{z_0}^2(x_{0:T_x})))$ as a diagonal-covariance Gaussian, whose mean and variance are inferred from the observed trajectory. 

\subsection{Variational lower bound}
\label{subsec:vlb}

Our goal is to maximize the marginal log-likelihood of observed trajectories $x_{0:T_x}$, parameterized by $\theta$, under the true data distribution $p(x_{0:T_x})$:
\begin{align}
    \label{eq:mllh}
    \max_\theta \mathbb{E}_{p(x_{0:T_x})}\left[\log p_\theta(x_{0:T_x})\right].
\end{align}
By introducing a joint variational posterior $q_\phi(z_0,c\mid x_{0:T_x})$, parameterized by $\phi$, we can decompose the expected marginal log-likelihood as follows (see Appendix~\ref{app:subsec:llh_decom}):
\begin{align}
    \label{eq:mllh_decom}
    \mathbb{E}_{p(x_{0:T_x})}\left[\log p_\theta(x_{0:T_x})\right] = \mathbb{E}_{p(x_{0:T_x})}\left[\ell_{\mathrm{VLB}}(\theta,\phi;x_{0:T_x}) + D_{\mathrm{KL}}(q_\phi(z_0,c\mid x_{0:T_x})\parallel p_\theta(z_0,c\mid x_{0:T_x}))\right],
\end{align}
where $\ell_{\mathrm{VLB}}(\theta,\phi;x_{0:T_x})$ is the variational lower bound (VLB), defined as
\begin{align}
    \label{eq:vlb}
    \ell_{\mathrm{VLB}}(\theta,\phi;x_{0:T_x}) = \mathbb{E}_{q_\phi(z_0,c\mid x_{0:T_x})}\left[\log p_\theta(x_{0:T_x},z_0,c)-\log q_\phi(z_0,c\mid x_{0:T_x})\right].
\end{align}
Since the KL divergence in Eq.~\ref{eq:mllh_decom} is non-negative, the VLB provides a lower bound on the marginal log-likelihood. We therefore maximize the expected VLB as a tractable training objective. In practice, we employ sampled trajectories from dataset $\mathcal{D}$ to construct a Monte Carlo estimate of the expected VLB:
\begin{align}
    \label{eq:vlb_expected}
    \mathcal{L}_{\mathrm{VLB}}(\theta,\phi) = \mathbb{E}_{(x_{0:T_x})\sim\mathcal{D}}\left[\ell_{\mathrm{VLB}}(\theta,\phi;x_{0:T_x})\right].
\end{align}

Substituting the factorized joint generative and variational distributions described in Section~\ref{subsec:assumption} into the VLB in Eq.~\ref{eq:vlb}, we obtain the final form of the VLB (see Appendix~\ref{app:subsec:vlb_final}):
\begin{align}
    \label{eq:vlb_final}
    \ell_{\mathrm{VLB}}(\theta,\phi;x_{0:T_x}) = \mathbb{E}_{q_\phi(z_0\mid x_{0:T_x})}\left[\log p_\theta(x_{0:T_x}\mid z_0)\right] - D_{\mathrm{KL}}(q_\phi(z_0\mid x_{0:T_x})\parallel p_\theta(z_0)),
\end{align}
where the prior over $z_0$ is a Gaussian mixture:
\begin{align}
    \label{eq:mixture_prior}
    p_\theta(z_0) = \sum_{c=1}^{K}p_\theta(c)\,p_\theta(z_0\mid c) = \sum_{c=1}^{K}\pi_c\,\mathcal{N}(z_0;\mu_{z_0}(c),\mathrm{diag}(\sigma_{z_0}^2(c))).
\end{align}
The first term in Eq.~\ref{eq:vlb_final} encourages accurate reconstruction of the observed trajectory $x_{0:T_x}$, while the second regularizes the initial latent representation $z_0$ towards the Gaussian-mixture prior. The VLB objective has the same general form as that of the standard latent ODE, except that the standard Gaussian prior is replaced by a Gaussian-mixture prior. During optimization, we use the reparameterization trick to sample $z_0=\mu_{z_0}(x_{0:T_x})+\sigma_{z_0}(x_{0:T_x})\odot\epsilon$, where $\epsilon\sim\mathcal{N}(0,I)$, and construct a Monte Carlo approximation of the expectations over $q_\phi(z_0\mid x_{0:T_x})$.

\begin{figure}[htbp]
    \centering
    \includegraphics[width=\textwidth]{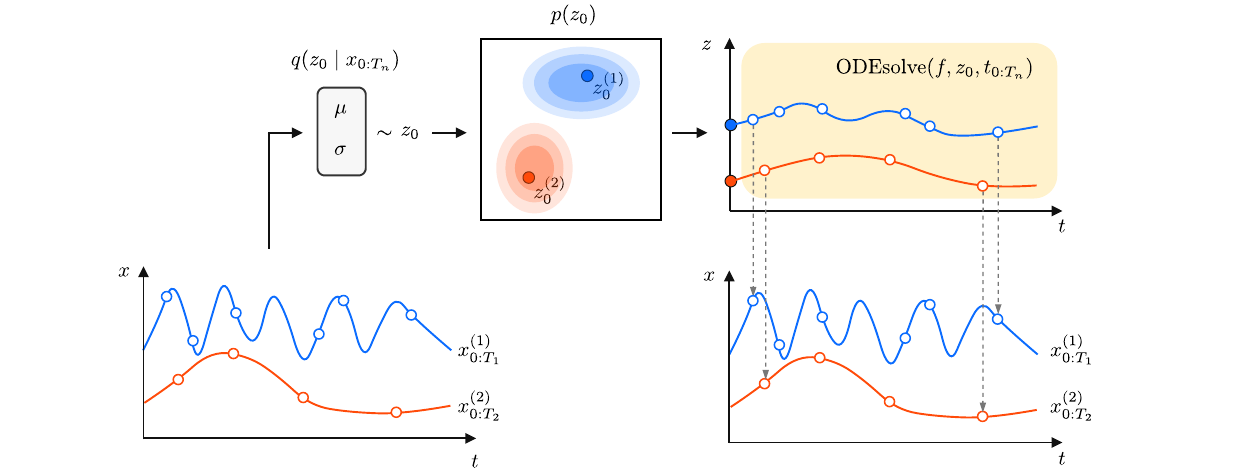}
    \caption{\textbf{Overview of L-ODE-GM.} An encoder infers a posterior distribution over the initial latent state $z_0$ from an observed trajectory. A Gaussian-mixture prior organizes latent embeddings into clusters, while a shared neural ODE evolves $z_0$ continuously over time. An emission model reconstructs observations from the resulting latent states, and cluster assignments are determined by the Gaussian-mixture responsibilities.}
    \label{fig:schema}
\end{figure}

The trajectory likelihood in Eq.~\ref{eq:vlb_final} can be further factorized as
\begin{align}
    \label{eq:vlb_llh}
    p_\theta(x_{0:T_x}\mid z_0) = \prod_{t=0}^{T_x}p_\theta(x_t\mid z_t) = \prod_{t=0}^{T_x}\mathcal{N}(x_t;\mu_{x_t}(z_t),\mathrm{diag}(\sigma_{x_t}^2(z_t))),
\end{align}
where each latent state $z_t$ is obtained by solving the ODE from $z_0$ using the vector field $f_\theta$. The first equality follows from the conditional independence of observations given the latent trajectory, while the second assumes Gaussian emission distributions for continuous observations. Alternatively, ordinal-logistic likelihoods \citep{mccullagh1980regression,vargas2020cumulative}, discretized Gaussian likelihoods \citep{cheng2020learned}, or mixed-type likelihoods \citep{nazabal2020handling} can be employed for other observation types. The trajectory reconstruction and clustering framework is illustrated in Fig.~\ref{fig:schema}.

\subsection{Model training and evaluation}
\label{subsec:training}

Following the training strategy of VaDE \citep{jiang2016variational}, we first pretrain the encoder and decoder using the reconstruction objective, without Gaussian-mixture regularization. After pretraining, we fit a Gaussian mixture model (GMM) to the encoded initial latent states to initialize the mixture prior. We then fine-tune the full VLB, jointly updating the encoder, decoder, and Gaussian-mixture parameters. The complete training procedure is summarized in Algorithm~\ref{algo:l-ode-gm}.

\begin{algorithm}[htb]
    \caption{L-ODE-GM}
    \label{algo:l-ode-gm}
    \SetKwInOut{Input}{Input}
    \SetKwInOut{Output}{Output}
    \SetKwInOut{Params}{Params}

    \Input{Dataset $\mathcal{D}$ of $N$ trajectories, initial encoder $q_\phi$, decoder $p_\theta$, cluster prior $p_\theta(c)$ and cluster-conditional prior $p_\theta(z_0\mid c)$.}
    \Params{Number of clusters $K$, pretraining steps $M_{\mathrm{PT}}$ and fine-tuning steps $M_{\mathrm{FT}}$.}
    \Output{Trained encoder $q_\phi$, decoder $p_\theta$ and Gaussian-mixture prior $p_\theta(z_0)$.}

    \For{$i=1$ \KwTo $M_{\mathrm{PT}}$}{
        Sample a minibatch of trajectories from $\mathcal{D}$\;
        For each trajectory, compute the reconstruction-only objective:
        \begin{align}
            \ell_{\mathrm{rec}}(\theta,\phi;x_{0:T_x}) = \mathbb{E}_{q_\phi(z_0\mid x_{0:T_x})}\left[\log p_\theta(x_{0:T_x}\mid z_0)\right] \notag
        \end{align}
        Compute the batch-averaged reconstruction objective $\mathcal{L}_{\mathrm{rec}}$\;
        Update the encoder and decoder parameters $\{\theta,\phi\}$ by maximizing $\mathcal{L}_{\mathrm{rec}}$\;
    }

    Encode each trajectory in $\mathcal{D}$ into its mean initial latent state $z_0^{(n)}=\mu_{z_0}(x_{0:T_n}^{(n)})$, $n=1,\dots,N$\;
    Fit a $K$-component diagonal-covariance GMM to $\{z_0^{(n)}\}_{n=1}^{N}$\;
    Initialize the Gaussian-mixture prior $p_\theta(z_0)$ in Eq.~\ref{eq:mixture_prior} using the fitted GMM means $\mu_{z_0}(c)$, diagonal variances $\mathrm{diag}(\sigma_{z_0}^2(c))$ and mixture weights $\pi_c$, for $c=1,\dots,K$\;

    \For{$i=1$ \KwTo $M_{\mathrm{FT}}$}{
        Sample a minibatch of trajectories from $\mathcal{D}$\;
        Compute the batch-averaged VLB objective $\mathcal{L}_{\mathrm{VLB}}$ in Eq.~\ref{eq:vlb_final} using the initialized $p_\theta(z_0)$\;
        Jointly update the encoder, decoder and mixture parameters $\{\theta,\phi\}$ by maximizing $\mathcal{L}_{\mathrm{VLB}}$\;
    }
\end{algorithm}

During evaluation, $z_0$ is deterministically set to the encoder posterior mean $\mu_{z_0}(x_{0:T_x})$. The most likely cluster is assigned to each trajectory according to
\begin{align}
    \label{eq:cluster_assign}
    c(x_{0:T_x}) = \arg\max_{c\in\{1,\dots,K\}}q_\phi(c\mid z_0=\mu_{z_0}(x_{0:T_x})),
\end{align}
where the cluster responsibility is computed analytically using Bayes' rule:
\begin{align}
    \label{eq:cluster_resp}
    q_\phi(c\mid z_0) = p_\theta(c\mid z_0) = \frac{p_\theta(c)\,p_\theta(z_0\mid c)}{\sum_{j=1}^{K}p_\theta(j)\,p_\theta(z_0\mid j)} = \frac{\pi_c\,\mathcal{N}(z_0;\mu_{z_0}(c),\mathrm{diag}(\sigma_{z_0}^2(c)))}{\sum_{j=1}^{K}\pi_j\,\mathcal{N}(z_0;\mu_{z_0}(j),\mathrm{diag}(\sigma_{z_0}^2(j)))}, \quad c=1,\dots,K.
\end{align}
Thus, cluster assignments are inferred directly from the learned latent representations without requiring ground-truth labels.

\subsection{Learning tasks}
\label{subsec:tasks}

Once the initial latent state $z_0$ is inferred, the learned neural ODE can generate trajectories at arbitrary timestamps. We consider three learning tasks for irregularly sampled time series:

\paragraph{Clustering.}
Given the full observation index set $\mathcal{I}=\{0,\dots,T_x\}$, we encode the trajectory into $q_\phi(z_0\mid x_{\mathcal{I}})$ and reconstruct $x_{\mathcal{I}}$ through the latent ODE. Cluster assignments are obtained using Eqs.~\ref{eq:cluster_assign} and \ref{eq:cluster_resp}.

\paragraph{Interpolation.}
Given a subset of observed indices $\mathcal{I}_{\mathrm{obs}}\subset\mathcal{I}$, we infer $q_\phi(z_0\mid x_{\mathcal{I}_{\mathrm{obs}}})$ and reconstruct the full trajectory $x_{\mathcal{I}}$ by evaluating the latent ODE at all timestamps, including those without observations.

\paragraph{Extrapolation.}
We divide each trajectory into an early observed context $\mathcal{I}_{\mathrm{obs}}=\{0,\dots,T_{\mathrm{obs}}\}$ and a future prediction interval $\mathcal{I}_{\mathrm{pred}}=\{T_{\mathrm{obs}}+1,\dots,T_x\}$. We infer $z_0$ from $x_{\mathcal{I}_{\mathrm{obs}}}$ and predict $x_{\mathcal{I}_{\mathrm{pred}}}$ by evolving the latent trajectory beyond the observed context.

For all three tasks, cluster assignments are evaluated using the initial latent state inferred from the available observations.

\section{Experiments}
\label{sec:experiments}

We evaluate L-ODE-GM on trajectory clustering, interpolation, and extrapolation using synthetic and real-world time-series datasets. We compare different encoder--decoder architectures, assess the benefits of joint fine-tuning and generative clustering over post-hoc clustering, and investigate robustness to irregular temporal sampling, observation noise, and limited observation contexts. We further evaluate an unsupervised criterion for selecting the number of clusters based on cross-fold clustering stability.

\paragraph{Benchmarks.}
We consider three time-series clustering benchmarks of increasing complexity, spanning synthetic periodic signals, simulated locomotion dynamics, and real-world speech sequences:
\begin{itemize}
    \item \textbf{Periodic.}
    A synthetic toy dataset comprising two classes of noisy one-dimensional periodic trajectories with distinct frequency and amplitude patterns. Each class contains 800 trajectories, each with 20 irregularly sampled observations over the interval $[0,5]$. We use a stratified 80/20 development--test split, followed by an 80/20 training--validation split within the development set.

    \item \textbf{Swimmer.}
    A synthetic dataset of eight-dimensional movement trajectories generated from the three-link Swimmer environment in MuJoCo \citep{towers2024gymnasium}. The swimmer moves through a fluid under sinusoidal actions, and we vary its link lengths to generate four classes of locomotion dynamics. Each class contains 800 trajectories, each with 40 irregularly sampled observations over $[0,5]$. We use the same stratified 80/20 development--test split and 80/20 training--validation split within the development set as for Periodic.

    \item \textbf{Vowels.}
    The Japanese Vowels dataset \citep{japanese_vowels_128} contains 640 real-world speech sequences represented by 12-dimensional features from nine speakers. The dataset is class-imbalanced, with 54--118 sequences per speaker, and contains variable-length sequences of 7--29 regularly sampled observations. The time axis is normalized by the maximum sequence length. We use a stratified 85/15 development--test split, followed by an 85/15 training--validation split within the development set.
\end{itemize}

To evaluate robustness to irregular temporal sampling, we control the coefficient of variation of the inter-observation gaps (\textbf{Gap CV}) in the synthetic datasets. A Gap CV of zero corresponds to regular sampling, while larger values indicate increasingly irregular observation intervals. The sampling procedure is described in Appendix~\ref{appsubsec:irrsample}. We also investigate robustness to observation noise by adding independent, zero-mean Gaussian noise to each feature at each observation time, with varying noise standard deviations. We further assess robustness to limited observation contexts by varying the proportion of observed time points available for interpolation and the fraction of the shortest trajectory duration used as the initial observed context for extrapolation.

\paragraph{Baselines.}
We compare three encoder--decoder configurations within the generative clustering framework:
\textbf{L-ODE-GM (ODE-RNN Enc.)}, which combines an ODE-RNN encoder with an ODE decoder;
\textbf{L-ODE-GM (RNN Enc.)}, which combines an RNN encoder with an ODE decoder; and
\textbf{RNN-VAE-GM}, which uses an RNN encoder and decoder with a Gaussian-mixture prior.
The recurrent components are implemented using gated recurrent units (GRUs) \citep{cho2014properties}. These configurations follow the training procedure described in Algorithm~\ref{algo:l-ode-gm}.

To assess the contribution of variational fine-tuning, we also evaluate \textbf{L-ODE-GM (ODE-RNN Enc., no FT)}, which omits the fine-tuning stage after Gaussian-mixture initialization. In addition, we compare against \textbf{L-ODE (ODE-RNN Enc.) + post-hoc GM}, which uses a standard latent ODE with a unimodal Gaussian prior \citep{Rubanova2019-yd}, followed by Gaussian-mixture clustering of the learned embeddings. This comparison isolates the benefit of incorporating the Gaussian-mixture prior into the generative model rather than applying clustering after representation learning.

\paragraph{Tasks and metrics.}
We evaluate the three learning tasks defined in Section~\ref{subsec:tasks}. For clustering, each model is conditioned on the full observed trajectory. For interpolation, a randomly selected subset of observation times is provided to the encoder, while the remaining observations are masked. For extrapolation, the observed context is defined by an initial fraction of the shortest trajectory duration, and the model predicts subsequent observations. Unless otherwise specified, the interpolation ratio is $0.5$ (50\% of observation time points are retained), and the extrapolation ratio is $0.5$ (the initial 50\% of the shortest trajectory duration is used as the observed context).

Across all tasks, we evaluate trajectory-level clustering using the Adjusted Rand Index (\textbf{ARI}) \citep{hubert1985comparing}, which measures agreement between inferred and ground-truth partitions while adjusting for chance. An ARI of 1 indicates perfect agreement, while values near zero indicate chance-level agreement. Reconstruction and prediction accuracy are measured using Mean Squared Error (\textbf{MSE}). For clustering and interpolation, MSE is evaluated over the full trajectory; for extrapolation, it is evaluated over the future prediction interval only. All clustering and reconstruction metrics are reported on the held-out test set, while cluster-number selection is evaluated using a separate validation set.

\subsection{Periodic}
\label{subsec:periodic}

\begin{figure}[ht]
    \centering
    \includegraphics[width=\textwidth]{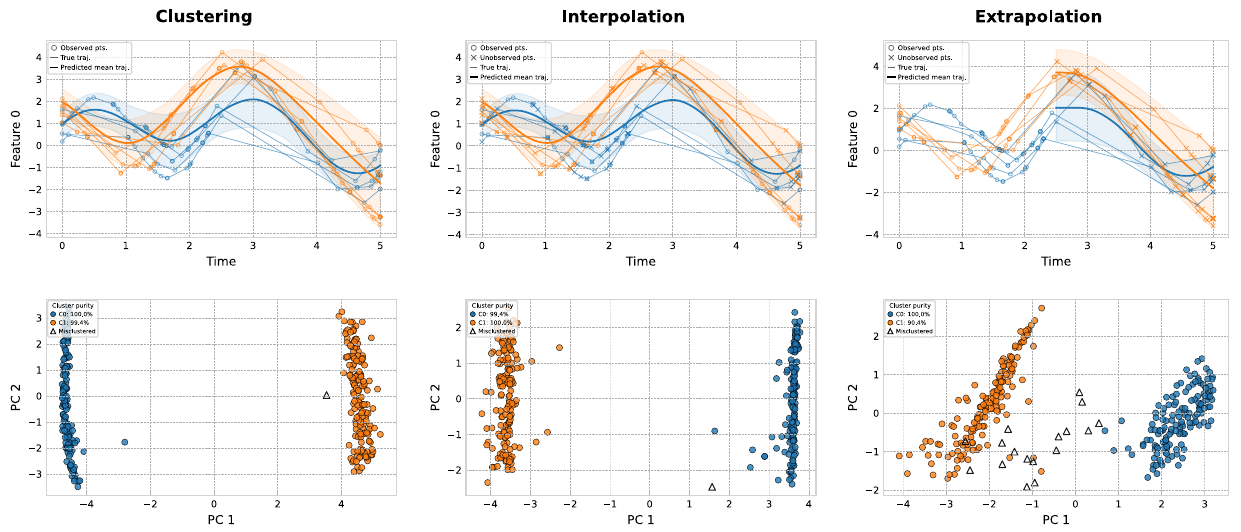}
    \caption{\textbf{Trajectory reconstruction and latent clustering on Periodic.}
    Reconstructed trajectories and latent cluster representations obtained using L-ODE-GM with an ODE-RNN encoder across clustering, interpolation, and extrapolation under irregular temporal sampling (Gap CV $=2$), without additional observation noise.}
    \label{fig:traj_latent_lode_odernn_periodic}
\end{figure}

\begin{figure}[ht]
    \centering
    \includegraphics[width=\textwidth]{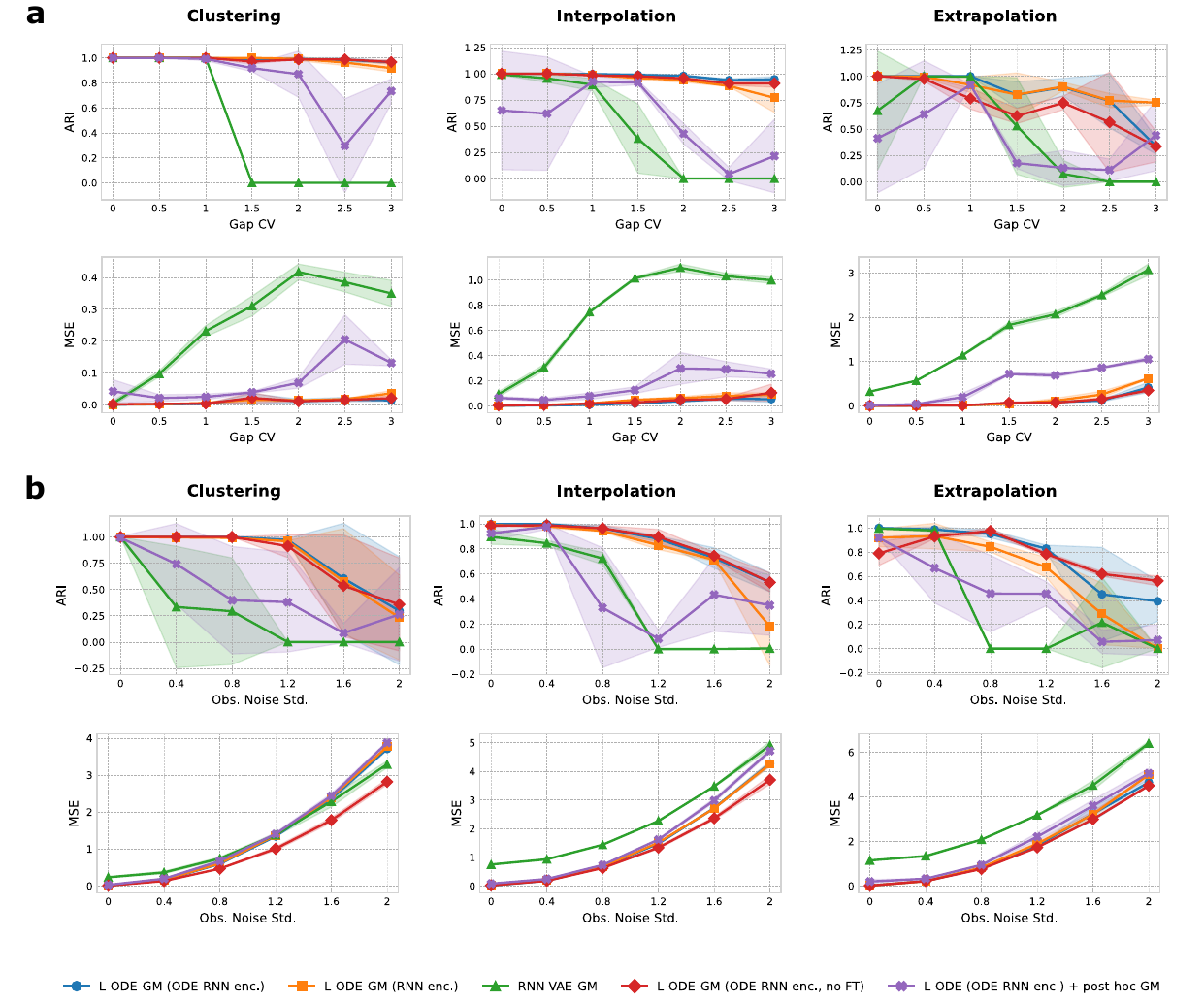}
    \caption{\textbf{Robustness to sampling irregularity and observation noise on Periodic.}
    Clustering performance (ARI) and reconstruction or prediction error (MSE) across the three tasks as a function of
    \textbf{(a)} temporal sampling irregularity (Gap CV), with no additional observation noise, and
    \textbf{(b)} observation-noise standard deviation, with Gap CV fixed at $1$. Solid lines indicate the mean across three random seeds, with shaded regions representing one standard deviation.}
    \label{fig:metrics_vs_gap_cv_vs_obs_noise_std_periodic}
\end{figure}

For the Periodic dataset, L-ODE-GM with an ODE-RNN encoder accurately reconstructs and clusters trajectories across all three tasks under irregular temporal sampling (Fig.~\ref{fig:traj_latent_lode_odernn_periodic}). The RNN encoder variant achieves comparable reconstruction and clustering performance. In contrast, RNN-VAE-GM and L-ODE with post-hoc GM perform well mainly under regular sampling, while their performance deteriorates as temporal irregularity increases. These models exhibit a higher proportion of misclustered trajectories and distorted class-wise mean reconstructions, with RNN-VAE-GM collapsing the trajectories into a single cluster in the clustering and interpolation tasks under irregular sampling (Figs.~\ref{fig:app_traj_latent_cluster_periodic}--\ref{fig:app_traj_latent_extrap_periodic} in Appendix~\ref{appsubsec:periodic}).

Figure~\ref{fig:metrics_vs_gap_cv_vs_obs_noise_std_periodic} compares the sensitivity of different models to sampling irregularity and observation noise. The L-ODE-GM variants with an ODE decoder consistently outperform RNN-VAE-GM in both clustering and reconstruction across the three tasks. Meanwhile, L-ODE-GM with ODE-RNN and RNN encoders generally achieves comparable performance, except in extrapolation, where the ODE-RNN encoder provides greater robustness in clustering under increasing observation noise (Fig.~\ref{fig:metrics_vs_gap_cv_vs_obs_noise_std_periodic}(b)). These results suggest that continuous-time latent evolution through the ODE decoder plays a more important role than the choice between RNN and ODE-RNN encoders for this dataset.

Joint fine-tuning further improves performance in several settings. Compared with its pretrained counterpart, L-ODE-GM with an ODE-RNN encoder achieves higher clustering accuracy under increasing sampling irregularity in extrapolation (Fig.~\ref{fig:metrics_vs_gap_cv_vs_obs_noise_std_periodic}(a)), as well as lower reconstruction error under increasing observation noise in clustering and interpolation (Fig.~\ref{fig:metrics_vs_gap_cv_vs_obs_noise_std_periodic}(b)). Moreover, L-ODE-GM consistently outperforms the post-hoc GM baseline in both clustering and reconstruction, despite sharing the same encoder--decoder architecture. This supports the benefit of jointly learning trajectory representations and Gaussian-mixture parameters through the variational objective.

Overall, L-ODE-GM appears more sensitive to observation noise than to sampling irregularity in these experiments. However, this comparison should be interpreted cautiously because the two perturbations are varied on different scales.

\begin{figure}[ht]
    \centering
    \includegraphics[width=\textwidth]{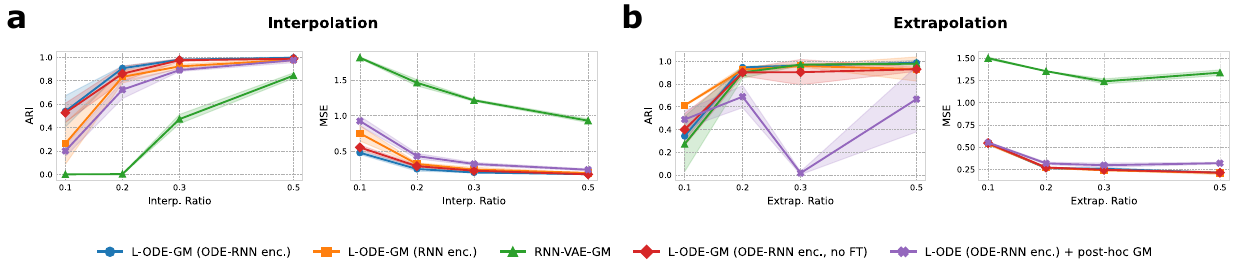}
    \caption{\textbf{Effect of observation context on Periodic.}
    Clustering accuracy (ARI) and reconstruction or prediction error (MSE) as the observation context varies in interpolation and extrapolation, with Gap CV $=1$ and observation-noise standard deviation $=0.4$.}
    \label{fig:metrics_vs_interp_extrap_ratio_periodic}
\end{figure}

Figure~\ref{fig:metrics_vs_interp_extrap_ratio_periodic} examines the effect of reducing the proportion of observations available to the encoder. Performance differences between models generally increase as the observation context becomes more limited. When only 10\% of observations are available, all models exhibit substantial performance degradation in both interpolation and extrapolation. Nevertheless, L-ODE-GM with an ODE-RNN encoder consistently achieves the highest ARI and lowest MSE across the evaluated observation ratios, while RNN-VAE-GM and L-ODE with post-hoc GM generally perform less well.

\subsection{Swimmer}
\label{subsec:swimmer}

\begin{figure}[ht]
    \centering
    \includegraphics[width=\textwidth]{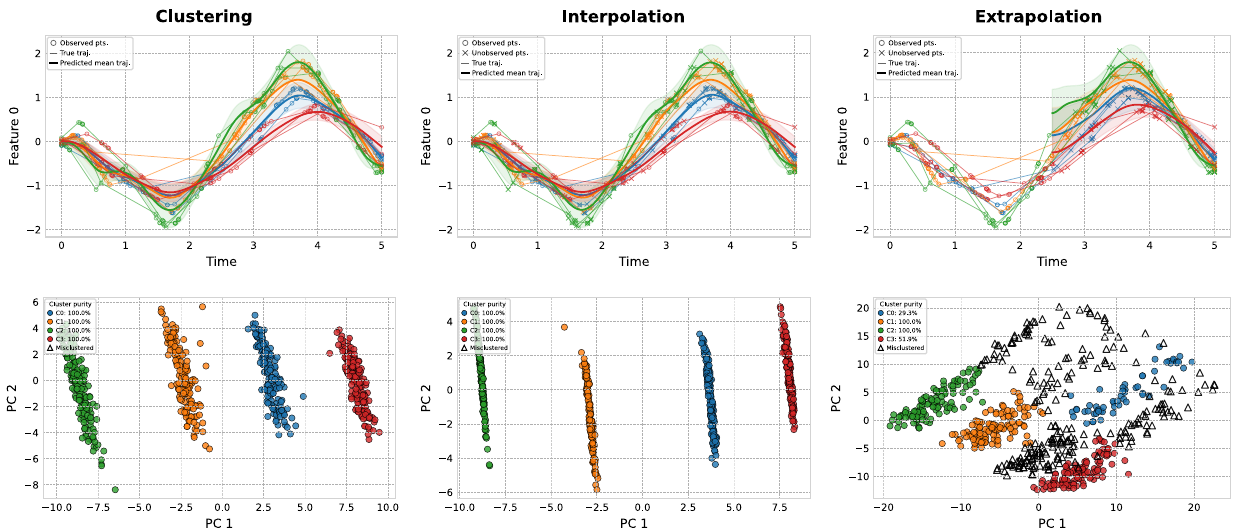}
    \caption{\textbf{Trajectory reconstruction and latent clustering on Swimmer.}
    Reconstructed locomotion trajectories and latent cluster representations obtained using L-ODE-GM with an ODE-RNN encoder across clustering, interpolation, and extrapolation under irregular temporal sampling (Gap CV $=2$), without additional observation noise.}
    \label{fig:traj_latent_lode_odernn_swimmer}
\end{figure}

For the more complex, multidimensional Swimmer dataset, L-ODE-GM with an ODE-RNN encoder achieves good reconstruction and clustering performance in the clustering and interpolation tasks under irregular temporal sampling (Fig.~\ref{fig:traj_latent_lode_odernn_swimmer}). However, distinguishing the four trajectory classes becomes more challenging in extrapolation when only early observations are available. Reconstructed trajectory snapshots are provided in Fig.~\ref{fig:app_snapshot_swimmer} in Appendix~\ref{appsubsec:swimmer}.

The L-ODE-GM variants generally achieve similar clustering and reconstruction performance and outperform RNN-VAE-GM and L-ODE with post-hoc GM. The latter two models exhibit noticeable misclustering even under regular sampling (Figs.~\ref{fig:app_traj_latent_cluster_swimmer}--\ref{fig:app_traj_latent_extrap_swimmer} in Appendix~\ref{appsubsec:swimmer}).

\begin{figure}[ht]
    \centering
    \includegraphics[width=\textwidth]{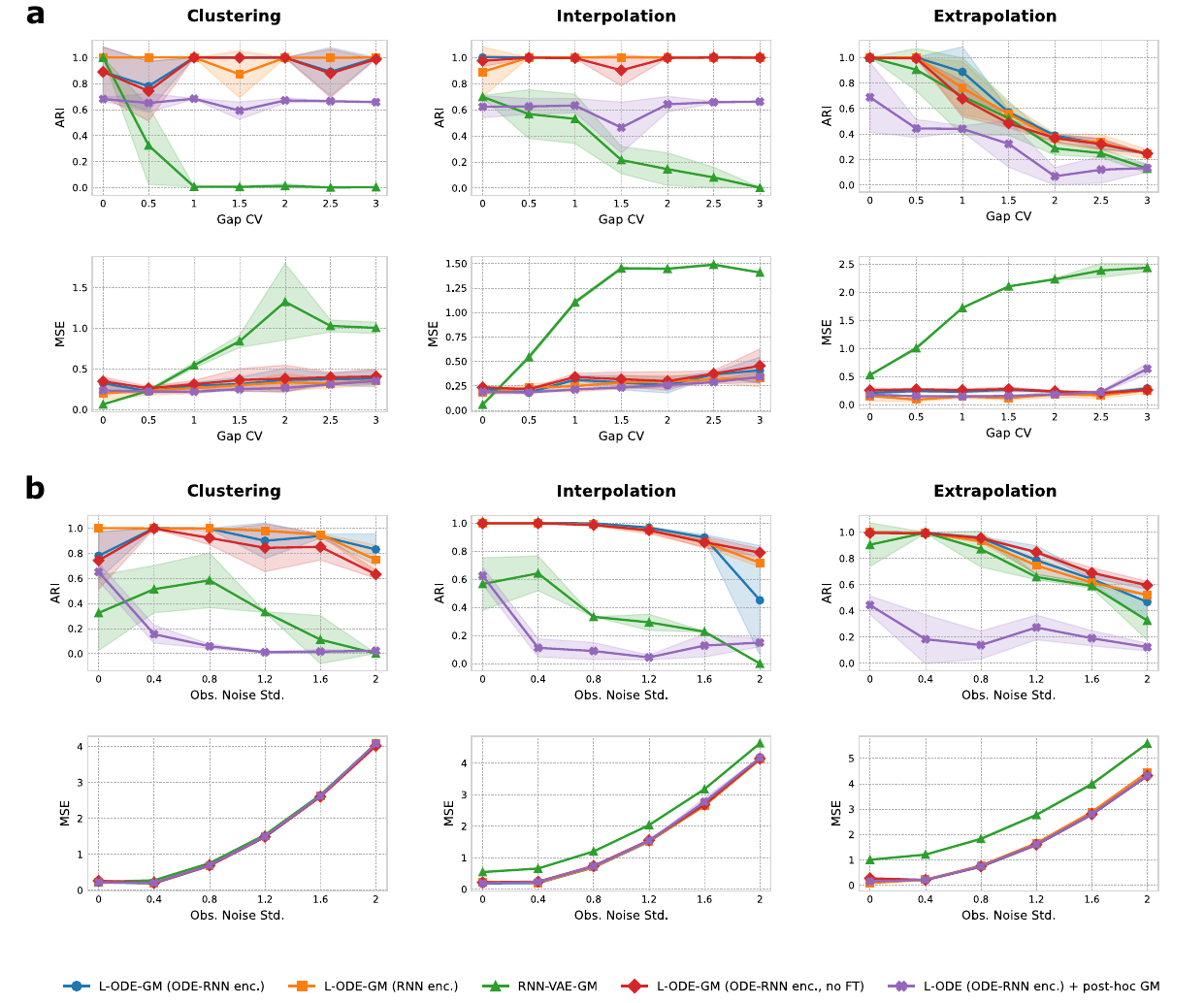}
    \caption{\textbf{Robustness to sampling irregularity and observation noise on Swimmer.}
    Clustering performance (ARI) and reconstruction or prediction error (MSE) across the three tasks as a function of
    \textbf{(a)} temporal sampling irregularity (Gap CV), with no additional observation noise, and
    \textbf{(b)} observation-noise standard deviation, with Gap CV fixed at $0.5$.}
    \label{fig:metrics_vs_gap_cv_vs_obs_noise_std_swimmer}
\end{figure}

Figure~\ref{fig:metrics_vs_gap_cv_vs_obs_noise_std_swimmer} compares model robustness to sampling irregularity and observation noise. The L-ODE-GM variants consistently achieve higher ARI and lower MSE than RNN-VAE-GM and L-ODE with post-hoc GM across the three tasks. Their performance also generally degrades more gradually as these perturbations increase, demonstrating greater robustness to irregular and noisy measurements. Nevertheless, in extrapolation with a fixed 50\% observation context, clustering accuracy declines substantially across all models as temporal sampling becomes increasingly irregular (Fig.~\ref{fig:metrics_vs_gap_cv_vs_obs_noise_std_swimmer}(a)). This suggests that inferring trajectory classes from early observations becomes more challenging when the available timestamps are highly irregular.

The pretrained L-ODE-GM performs similarly to its fine-tuned counterpart in most settings. An exception occurs in the clustering task under increasing observation noise, where fine-tuning provides a more noticeable improvement (Fig.~\ref{fig:metrics_vs_gap_cv_vs_obs_noise_std_swimmer}(b)).

\begin{figure}[htbp!]
    \centering
    \includegraphics[width=\textwidth]{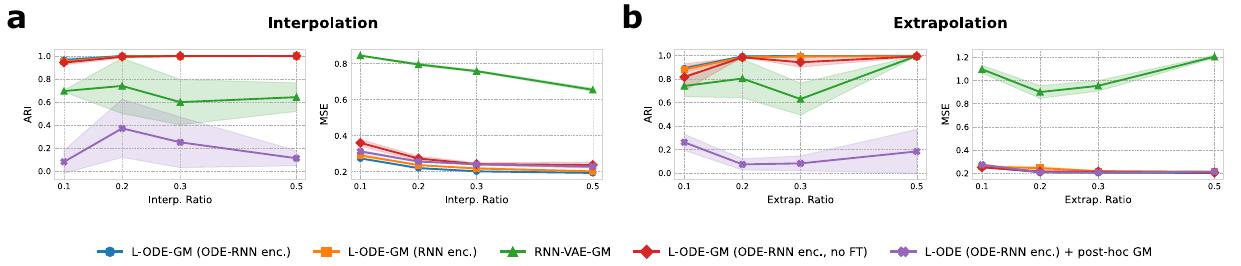}
    \caption{\textbf{Effect of observation context on Swimmer.}
    Clustering accuracy (ARI) and reconstruction or prediction error (MSE) as the observation context varies in interpolation and extrapolation, with Gap CV $=0.5$ and observation-noise standard deviation $=0.4$.}
    \label{fig:metrics_vs_interp_extrap_ratio_swimmer}
\end{figure}

Figure~\ref{fig:metrics_vs_interp_extrap_ratio_swimmer} examines robustness to limited observation contexts in interpolation and extrapolation. The L-ODE-GM variants maintain relatively stable clustering and reconstruction performance as the available context decreases, with only a modest decline in extrapolation clustering accuracy even when the observed context is reduced to 10\%. These results demonstrate the ability of L-ODE-GM to infer meaningful trajectory representations from limited observations.

\subsection{Vowels}
\label{subsec:vowels}

\begin{figure}[ht]
    \centering
    \includegraphics[width=\textwidth]{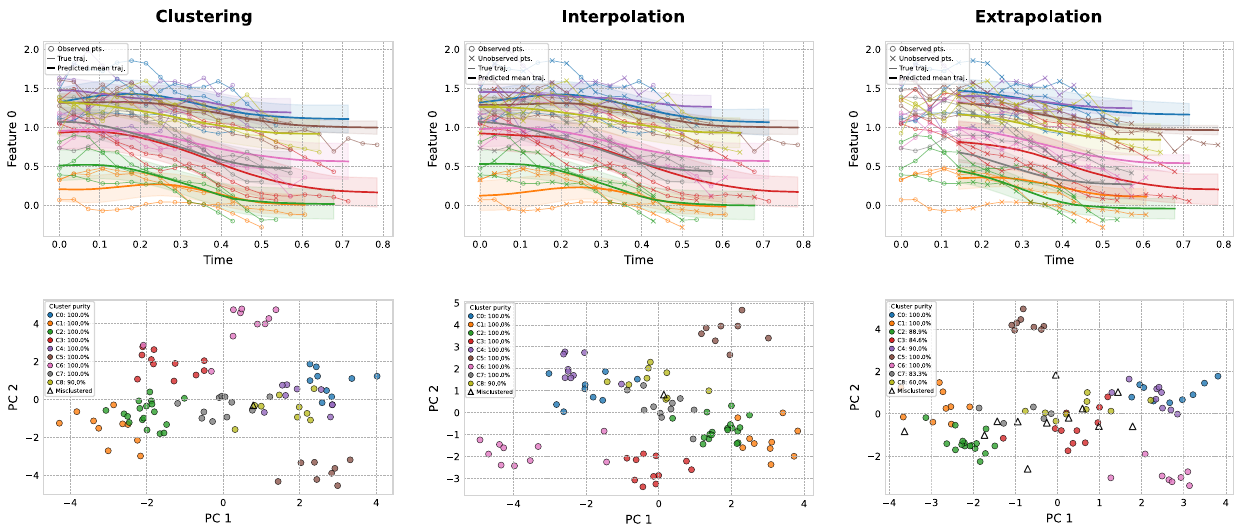}
    \caption{\textbf{Trajectory reconstruction and latent clustering on Japanese Vowels.}
    Reconstructed speech-feature sequences and latent cluster representations obtained using L-ODE-GM with an ODE-RNN encoder across clustering, interpolation, and extrapolation tasks. The dataset contains nine speaker classes with variable-length sequences.}
    \label{fig:traj_latent_lode_odernn_vowels}
\end{figure}

Unlike the two synthetic datasets, Japanese Vowels consists of real-world, regularly sampled speech sequences with variable lengths and imbalanced speaker classes. Figure~\ref{fig:traj_latent_lode_odernn_vowels} illustrates the reconstructed trajectories and latent clustering structure across the nine speaker classes for the three tasks. Corresponding results for the other models are provided in Figs.~\ref{fig:app_traj_latent_cluster_vowels}--\ref{fig:app_traj_latent_extrap_vowels} in Appendix~\ref{appsubsec:vowels}.

Table~\ref{tab:vowels} summarizes clustering and reconstruction performance across models and tasks. Overall, L-ODE-GM with an ODE-RNN encoder achieves the strongest performance, obtaining the highest ARI in clustering and interpolation, together with the lowest MSE across all three tasks. The RNN encoder variant achieves a slightly higher ARI in extrapolation, while matching the ODE-RNN variant's reported MSE. The pretrained L-ODE-GM generally provides the next-best results, whereas RNN-VAE-GM and L-ODE with post-hoc GM perform less well. These findings are consistent with the advantages of continuous-time latent dynamics and joint generative clustering observed on the synthetic benchmarks.

\begin{table}[ht]
    \centering
    \caption{\textbf{Clustering and reconstruction performance on Japanese Vowels.}
    Adjusted Rand Index (ARI; higher is better) and Mean Squared Error (MSE; lower is better) across clustering, interpolation, and extrapolation. Bold and underlined entries indicate the best and second-best reported results, respectively.}
    \resizebox{\textwidth}{!}{%
        \begin{tabular}{c|ccc|ccc}
        \toprule
        & \multicolumn{3}{c|}{ARI $\uparrow$}
        & \multicolumn{3}{c}{MSE $\downarrow$} \\
        \midrule
        Model/Task
        & Clustering
        & Interpolation
        & Extrapolation
        & Clustering
        & Interpolation
        & Extrapolation \\
        \midrule

        L-ODE-GM (ODE-RNN enc.)
        & $\textbf{0.962}_{(0.013)}$
        & $\textbf{0.953}_{(0.026)}$
        & $\underline{0.725}_{(0.029)}$
        & $\textbf{0.004}_{(0.000)}$
        & $\textbf{0.005}_{(0.000)}$
        & $\textbf{0.013}_{(0.000)}$ \\

        L-ODE-GM (RNN enc.)
        & $0.890_{(0.090)}$
        & $0.829_{(0.093)}$
        & $\textbf{0.746}_{(0.051)}$
        & $\underline{0.005}_{(0.000)}$
        & $\underline{0.006}_{(0.000)}$
        & $\textbf{0.013}_{(0.000)}$ \\

        RNN-VAE-GM
        & $0.811_{(0.127)}$
        & $0.619_{(0.050)}$
        & $0.660_{(0.076)}$
        & $\underline{0.005}_{(0.000)}$
        & $0.014_{(0.001)}$
        & $0.015_{(0.000)}$ \\

        L-ODE-GM (ODE-RNN enc., no FT)
        & $\underline{0.906}_{(0.036)}$
        & $\underline{0.904}_{(0.017)}$
        & $0.702_{(0.036)}$
        & $\underline{0.005}_{(0.000)}$
        & $\underline{0.006}_{(0.000)}$
        & $\underline{0.014}_{(0.000)}$ \\

        L-ODE (ODE-RNN enc.) + post-hoc GM
        & $0.777_{(0.058)}$
        & $0.815_{(0.037)}$
        & $0.490_{(0.127)}$
        & $0.013_{(0.000)}$
        & $0.013_{(0.001)}$
        & $0.021_{(0.003)}$ \\

        \bottomrule
        \end{tabular}%
    }
    \label{tab:vowels}
\end{table}

\begin{figure}[ht]
    \centering
    \includegraphics[width=\textwidth]{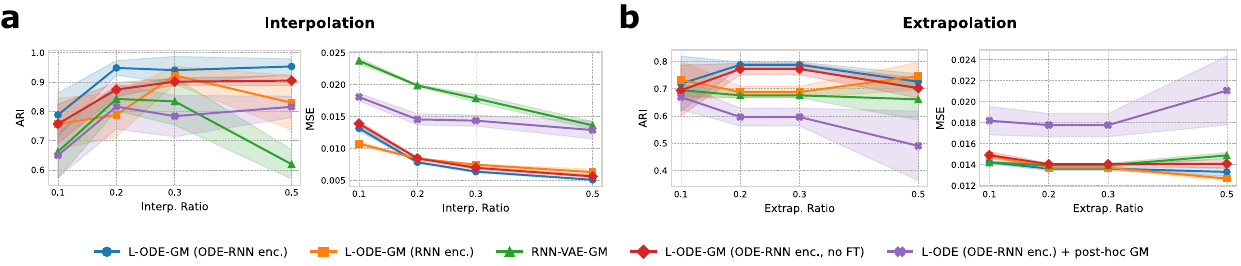}
    \caption{\textbf{Effect of observation context on Japanese Vowels.}
    Clustering accuracy (ARI) and reconstruction or prediction error (MSE) as the observation context varies in interpolation and extrapolation.}
    \label{fig:metrics_vs_interp_extrap_ratio_vowel}
\end{figure}

Figure~\ref{fig:metrics_vs_interp_extrap_ratio_vowel} further compares performance across different observation ratios for interpolation and extrapolation. L-ODE-GM with an ODE-RNN encoder generally maintains the best clustering and reconstruction performance, followed by the other L-ODE-GM variants. RNN-VAE-GM and L-ODE with post-hoc GM consistently exhibit lower clustering accuracy and higher reconstruction or prediction error. This demonstrates the effectiveness of L-ODE-GM when only partial speech sequences are available.

\subsection{Cluster number selection}
\label{subsec:k_select}

We investigate unsupervised cluster-number selection by measuring the stability of cluster assignments across training folds. For each candidate number of clusters $K\in\mathcal{K}$, we independently train $F=5$ fold-specific L-ODE-GM models with ODE-RNN encoders and evaluate their cluster assignments on a common held-out validation set. Let $\hat{\mathbf{c}}_K^{(i)}$ denote the predicted cluster labels of all validation trajectories obtained from the model trained on fold $i$.

We quantify clustering stability using the mean pairwise ARI between the cluster assignments produced by different folds:
\begin{align}
    \label{eq:k_stability}
    S(K) = \frac{2}{F(F-1)}
    \sum_{i=1}^{F-1}\sum_{j=i+1}^{F}
    \mathrm{ARI}\left(\hat{\mathbf{c}}_K^{(i)},\hat{\mathbf{c}}_K^{(j)}\right).
\end{align}
The number of clusters is then estimated by maximizing the cross-fold stability:
\begin{align}
    \label{eq:k_best}
    \hat{K} = \arg\max_{K\in\mathcal{K}} S(K).
\end{align}
Unlike ARI evaluated against ground-truth labels, this criterion measures the reproducibility of inferred cluster assignments across independently trained models without requiring labelled data. In practice, stability can be complemented by examining the minimum cluster occupancy and the interpretability of the inferred clusters. These additional checks help identify solutions containing nearly empty clusters or partitions that are stable but do not provide meaningful distinctions between trajectory patterns.

\begin{figure}[ht]
    \centering
    \includegraphics[width=\textwidth]{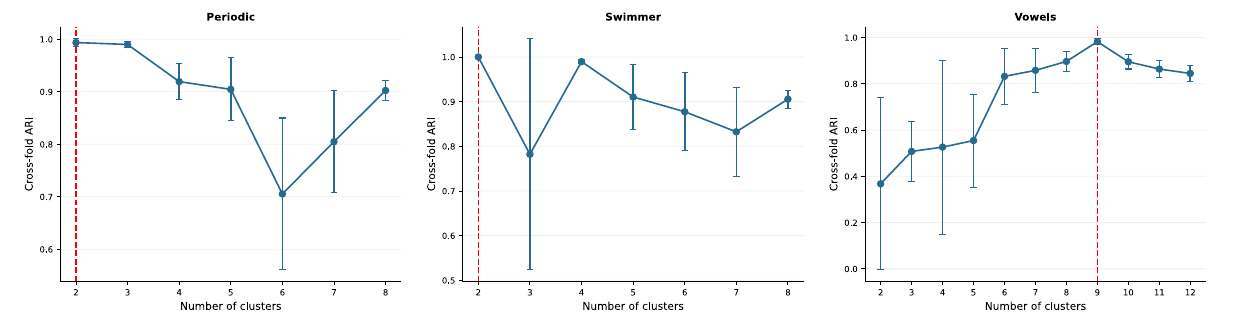}
    \caption{\textbf{Cluster-number selection based on cross-fold stability.}
    Mean pairwise ARI across five fold-specific L-ODE-GM models as a function of the number of clusters $K$, evaluated on a common held-out validation set. The panels correspond to Periodic, Swimmer, and Vowels, with ground-truth cluster numbers of $2$, $4$, and $9$, respectively. Each point represents the mean ARI over the 10 unique fold pairs, with error bars indicating the standard deviation. Red dashed vertical lines indicate the values of $K$ achieving the highest mean cross-fold ARI.}
    \label{fig:k_select}
\end{figure}

Figure~\ref{fig:k_select} presents the mean cross-fold ARI for different values of $K$ on the three benchmarks. The estimated cluster numbers are $\hat{K}=2$, $2$, and $9$ for Periodic, Swimmer, and Vowels, respectively, compared with the ground-truth values of $2$, $4$, and $9$. Thus, the stability criterion correctly identifies the number of clusters for Periodic and Vowels.

For Swimmer, the maximum stability occurs at $K=2$, although the stability score at the ground-truth $K=4$ is very close to the maximum. This suggests that the four-cluster solution is nearly as reproducible across training folds as the selected two-cluster partition. Overall, these results demonstrate the usefulness of cross-fold clustering stability for unsupervised cluster-number selection, while illustrating that highly stable partitions may not always capture the full underlying cluster structure.

\section{Discussion}
\label{sec:discussion}

Our experiments demonstrate the effectiveness of L-ODE-GM for joint trajectory clustering and reconstruction, particularly under irregular temporal sampling, observation noise, and limited observation contexts. The results highlight the benefits of continuous-time latent dynamics and joint variational fine-tuning over recurrent and post-hoc clustering approaches. Cross-fold clustering stability also provides a practical criterion for unsupervised cluster-number selection, although complementary checks on cluster occupancy and interpretability remain important for identifying meaningful cluster structures.

A limitation of the current framework is its assumption of a common temporal origin across trajectories. Although L-ODE-GM accommodates irregular observation intervals and variable-length sequences, it does not explicitly account for differences in the underlying progression stage at which individuals are first observed. This assumption is particularly restrictive for longitudinal healthcare data, such as neurodegenerative disease studies, where patients may enter a cohort at different stages of disease progression. Aligning trajectories by their first recorded observation may therefore confound differences in disease stage with genuine differences in progression patterns. Disease progression modelling approaches have addressed this challenge by characterizing temporal and phenotypic heterogeneity \citep{young2024disease}. For example, Subtype and Stage Inference (SuStaIn) identifies disease subtypes and their progression stages from biomarker measurements \citep{young2018sustain}, while SubLign explicitly models temporal misalignment caused by interval censoring to learn disease subtypes from longitudinal observations \citep{chen2022sublign}.

A promising direction for future work is to extend L-ODE-GM with a subject-specific temporal offset that aligns each observed trajectory with an underlying disease timeline. Rather than assuming that the first observation corresponds to a common progression stage, the extended model would infer both the initial latent representation and a temporal offset for each individual. The neural ODE would then evolve the latent state along an aligned timeline, allowing trajectory reconstruction, clustering, and temporal alignment to be learned jointly through variational inference. Such an extension could better separate heterogeneity in disease progression patterns from differences in observation timing, enabling the application of L-ODE-GM to longitudinal neuroimaging and other clinical datasets where disease onset and progression stages are not directly observed.


\bibliographystyle{plainnat}
\bibliography{main}

\clearpage 
\appendix

\section{Extended derivations}
\subsection{Log-likelihood decomposition}
\label{app:subsec:llh_decom}
The expected marginal log-likelihood in Eq.~\ref{eq:mllh} can be decomposed into the VLB and a KL divergence term as follows:
\begin{align}
    \label{app:eq:vlb_decom}
    & \mathbb{E}_{p(x_{0:T_x})} \left[\log p_\theta(x_{0:T_x})\right] \notag \\
    =& \mathbb{E}_{p(x_{0:T_x})} \left[\mathbb{E}_{q_\phi(z_0, c \mid x_{0:T_x})} \left[\log p_\theta(x_{0:T_x})\right] \right] \\
    =& \mathbb{E}_{p(x_{0:T_x})} \left[\mathbb{E}_{q_\phi(z_0, c \mid x_{0:T_x})} \left[\log \frac{p_\theta(x_{0:T_x}, z_0, c)}{p_\theta(z_0, c \mid x_{0:T_x} )} \right] \right] \\
    =& \mathbb{E}_{p(x_{0:T_x})} \left[\mathbb{E}_{q_\phi(z_0, c \mid x_{0:T_x})} \left[\log \frac{p_\theta(x_{0:T_x}, z_0, c)}{q_\phi(z_0, c \mid x_{0:T_x})} \frac{q_\phi(z_0, c \mid x_{0:T_x})}{p_\theta(z_0, c \mid x_{0:T_x})}
    \right] \right] \\
    =& \mathbb{E}_{p(x_{0:T_x})} \left[\mathbb{E}_{q_\phi(z_0, c \mid x_{0:T_x})} \left[\log \frac{p_\theta(x_{0:T_x}, z_0, c)}{q_\phi(z_0, c \mid x_{0:T_x})} \right] \right. \notag \\
    & \phantom{\mathbb{E}_{p(x_{0:T_x})} } + \left. \mathbb{E}_{q_\phi(z_0, c \mid x_{0:T_x})} \left[\log \frac{q_\phi(z_0, c \mid x_{0:T_x})}{p_\theta(z_0, c \mid x_{0:T_x})} \right] \right] \\
    =& \mathbb{E}_{p(x_{0:T_x})} \big[ \underbrace{\mathbb{E}_{q_\phi\left(z_0, c \mid x_{0:T_x}\right)} \left[ \log p_\theta\left(x_{0:T_x}, z_0, c \right) - \log q_\phi\left(z_0, c \mid x_{0:T_x} \right) \right]}_{\ell_{\mathrm{VLB}}(\theta, \phi ; x_{0:T_x}) } \notag \\
    & \phantom{\mathbb{E}_{p(x_{0:T_x})} } + D_{\mathrm {KL}}(q_\phi(z_0, c \mid x_{0:T_x}) \parallel p_{\theta}(z_0, c \mid x_{0:T_x})) \big]
\end{align}

\subsection{VLB decomposition}
\label{app:subsec:vlb_final}
Substituting the factorized joint generative distribution in Eq.~\ref{eq:joint_decom} and the variational posterior in Eq.~\ref{eq:posterior_decom} into the VLB defined in Eq.~\ref{eq:vlb}, we obtain:
\begin{align}
    \label{app:eq:mllh_decom}
    & \ell_{\mathrm{VLB}}\left(\theta, \phi; x_{0:T_x}\right) \notag \\
    =& \mathbb{E}_{q_\phi\left(z_0 \mid x_{0:T_x}\right) \, q_\phi\left(c \mid z_0\right)} \left[ \log p_\theta\left(x_{0:T_x} \mid z_0 \right) + \log p_\theta\left(z_0 \mid c \right) + \log p_\theta\left(c \right) - \log q_\phi\left(z_0 \mid x_{0:T_x}\right) - \log q_\phi\left(c \mid z_0\right) \right] \\
    =& \mathbb{E}_{q_\phi\left(z_0 \mid x_{0:T_x}\right)} \left[ \log p_\theta\left(x_{0:T_x} \mid z_0 \right) \right] + \mathbb{E}_{q_\phi\left(z_0 \mid x_{0:T_x}\right) \, q_\phi\left(c \mid z_0\right)} \left[ \log \frac{p_\theta\left(z_0 \mid c \right) \, p_\theta\left(c \right)}{q_\phi\left(c \mid z_0\right)} - \log q_\phi\left(z_0 \mid x_{0:T_x}\right) \right] \\
    =& \mathbb{E}_{q_\phi\left(z_0 \mid x_{0:T_x}\right)} \left[ \log p_\theta\left(x_{0:T_x} \mid z_0 \right) \right] + \mathbb{E}_{q_\phi\left(z_0 \mid x_{0:T_x}\right)} \left[ \log p_{\theta, \phi}\left(z_0 \right) - \log q_\phi\left(z_0 \mid x_{0:T_x}\right) \right] \\
    =& \mathbb{E}_{q_\phi\left(z_0 \mid x_{0:T_x}\right)} \left[ \log p_\theta\left(x_{0:T_x} \mid z_0 \right) \right] - \mathbb{E}_{q_\phi\left(z_0 \mid x_{0:T_x}\right)} \left[ \log \frac{q_\phi\left(z_0 \mid x_{0:T_x}\right)}{p_{\theta}\left(z_0 \right)} \right] \\
    =& \mathbb{E}_{q_\phi\left(z_0 \mid x_{0:T_x}\right)} \left[ \log p_\theta\left(x_{0:T_x} \mid z_0 \right) \right] -   D_{\mathrm {KL}}(q_\phi(z_0 \mid x_{0:T_x}) \parallel p_{\theta}(z_0)) 
\end{align}

\clearpage

\section{Experiment setup}
\label{app:experiment_setup}

\subsection{Irregular sampling procedure}
\label{appsubsec:irrsample}

To evaluate robustness to irregular temporal sampling, we generate observation timestamps with controlled variability in the intervals between consecutive observations. As introduced in Section~\ref{sec:experiments}, we characterize sampling irregularity using the coefficient of variation of the inter-observation gaps (\textbf{Gap CV}):
\begin{align}
    \label{app:eq:gap_cv}
    \mathrm{CV}(\Delta)
    = \frac{\sqrt{\mathrm{Var}(\Delta)}}{\mathbb{E}[\Delta]}
    = \lambda,
\end{align}
where $\Delta$ denotes a random inter-observation gap and $\lambda\geq 0$ controls the degree of temporal irregularity. A value of $\lambda=0$ corresponds to regular sampling, while larger values produce increasingly variable observation intervals.

For a trajectory $n$ with $T_n+1$ observations over the interval $[0,T_{\max}]$, we construct its observation timestamps $t_{0:T_n}^{(n)}$ from $T_n$ positive inter-observation gaps. When $\lambda>0$, these gaps are independently sampled from a Gamma distribution with shape parameter $\alpha$ and rate parameter $\beta$:
\begin{align}
    \label{app:eq:gamma_gap}
    \Delta_i^{(n)} &\sim \mathrm{Gamma}(\alpha,\beta),
    \quad i=1,\dots,T_n, \notag\\
    \mathbb{E}[\Delta_i^{(n)}] &= \frac{\alpha}{\beta}
    = \frac{T_{\max}}{T_n}, \notag\\
    \mathrm{CV}(\Delta_i^{(n)}) &= \frac{1}{\sqrt{\alpha}}
    = \lambda.
\end{align}
Accordingly, the distribution parameters are chosen as
\begin{align}
    \label{app:eq:gamma_params}
    \alpha = \lambda^{-2},
    \qquad
    \beta = \frac{\alpha T_n}{T_{\max}}.
\end{align}

To ensure that each trajectory spans the fixed interval $[0,T_{\max}]$, we normalize the sampled gaps and construct timestamps by cumulative summation:
\begin{align}
    \label{app:eq:irregular_times}
    \widetilde{\Delta}_i^{(n)}
    &= \frac{\Delta_i^{(n)}}{\sum_{j=1}^{T_n}\Delta_j^{(n)}}T_{\max},
    \notag\\
    t_i^{(n)}
    &= \sum_{j=1}^{i}\widetilde{\Delta}_j^{(n)},
    \quad i=1,\dots,T_n,
\end{align}
with $t_0^{(n)}=0$ and $t_{T_n}^{(n)}=T_{\max}$. This normalization preserves the relative spacing of the sampled gaps while fixing the trajectory endpoints. The parameter $\lambda$ controls the variability of the underlying Gamma distribution, although the empirical Gap CV of an individual sampled trajectory may differ from its specified value.

For regular sampling ($\lambda=0$), timestamps are instead placed on a uniform grid:
\begin{align}
    \label{app:eq:regular_times}
    t_i^{(n)}
    = \frac{i}{T_n}T_{\max},
    \quad i=0,\dots,T_n.
\end{align}

In the synthetic Periodic and Swimmer experiments, we use subject-specific observation grids rather than a single shared grid. For Periodic, timestamps are independently generated for each trajectory. For Swimmer, independently generated grids are indexed by the within-class sample index and reused across the four morphology classes for corresponding indices. Thus, trajectories generally have different observation times while sharing the same temporal origin and duration. For Japanese Vowels, the original regularly sampled, variable-length sequences are retained.

For multivariate trajectories, the sampling procedure can be extended to feature-wise observation patterns, where different features are observed at different timestamps. Let $\mathcal{T}_{n,d}$ denote the observation times of feature $d$ for trajectory $n$, with $d=1,\dots,D$. The full observation set is then defined as
\begin{align}
    \label{app:eq:feature_time_union}
    \mathcal{T}_n
    = \bigcup_{d=1}^{D}\mathcal{T}_{n,d}.
\end{align}
Feature-wise missingness can be represented using a binary observation mask:
\begin{align}
    \label{app:eq:feature_mask}
    m_n(t,d)
    = \begin{cases}
        1, & t\in\mathcal{T}_{n,d},\\
        0, & \text{otherwise},
    \end{cases}
\end{align}
where $m_n(t,d)$ indicates whether feature $d$ of trajectory $n$ is observed at time $t$. This formulation accommodates asynchronous measurements and feature-specific missing observations. However, feature-wise irregular sampling is not considered in the reported experiments, where all features within each trajectory share the same observation timestamps.

\subsection{Benchmark construction}
\label{appsubsec:benchmarks}

\paragraph{Periodic.}
We generate two classes of one-dimensional periodic trajectories with time-varying amplitude and frequency. Each class $c\in\{1,2\}$ is characterized by a ground-truth trajectory prototype:
\begin{align}
    \label{app:eq:periodic}
    x_c(t) = A_c(t)\sin(\varphi_c(t)),
\end{align}
where the amplitude $A_c(t)$ and frequency $\nu_c(t)$ vary linearly over the interval $[0,5]$:
\begin{align}
    \label{app:eq:periodic_params}
    A_c(t) &= 1 + (A_{c,\mathrm{end}}-1)\frac{t}{5}, \notag\\
    \nu_c(t) &= 0.5 + (\nu_{c,\mathrm{end}}-0.5)\frac{t}{5}.
\end{align}
The phase is initialized at $\varphi_c(0)$ and updated at consecutive observation times according to
\begin{align}
    \label{app:eq:periodic_phase}
    \varphi_c(t_i)
    = \varphi_c(t_{i-1})
    + 2\pi\nu_c(t_i)(t_i-t_{i-1}).
\end{align}

The two classes share the same initial amplitude and frequency but differ in their final amplitudes, final frequencies, and initial phases. Specifically, $(A_{c,\mathrm{end}},\nu_{c,\mathrm{end}},\varphi_c(0))$ is set to $(3,0.3,0)$ for class 1 and $(5,0.1,2)$ for class 2. These parameters produce distinct oscillatory patterns with different amplitude growth and frequency evolution.

To introduce within-class variability, each trajectory is generated by adding a random vertical offset to its class prototype, consisting of independent samples from $\mathcal{N}(0,0.1^2)$ and $\mathrm{Uniform}(0,2)$. Additional Gaussian observation noise is applied only in the corresponding noise-robustness experiments.

\paragraph{Swimmer.}
We generate four classes of locomotion trajectories using the three-link Swimmer environment in MuJoCo \citep{towers2024gymnasium}. The classes are distinguished by swimmer morphology: the length of each link is set to $0.10$, $0.08$, $0.06$, and $0.12$ for classes 1--4, respectively. All other physical and control parameters are shared across classes.

The swimmer is controlled by a sinusoidal action policy:
\begin{align}
    \label{app:eq:swimmer_action}
    u_j(t)
    = a_j\sin(2\pi\nu_j t+\varphi_j+\xi_j),
    \quad j=1,2,
\end{align}
where $a_j$, $\nu_j$, and $\varphi_j$ denote the amplitude, frequency, and initial phase of actuator $j$, respectively. We set $(a_1,a_2)=(0.4,0.4)$, $(\nu_1,\nu_2)=(0.25,0.75)$, and $(\varphi_1,\varphi_2)=(0,\pi/2)$. The phase perturbations are independently sampled as $\xi_j\sim\mathcal{N}(0,0.2^2)$ for each rollout.

The environment uses a fluid viscosity of $0.1$, a capsule radius of $0.1$, and a reset noise scale of $0.1$. By varying only the link lengths while maintaining the same control policy, the four classes exhibit distinct locomotion dynamics associated with different swimmer morphologies.

\paragraph{Vowels.}
For the Japanese Vowels dataset \citep{japanese_vowels_128}, the nine speaker identities serve as the ground-truth classes. We retain the original acoustic feature sequences without additional temporal subsampling or feature normalization. The observation times are represented on a common time axis normalized by the maximum sequence length, preserving the variable lengths of individual sequences.

\subsection{Model configurations and hyperparameters}
\label{appsubsec:hyperparameters}

Table~\ref{tab:app_hyperparameters} summarizes the model architectures and training hyperparameters across the three benchmarks. We group shared configurations and model components to avoid redundant entries. The ODE-RNN encoder is shared by L-ODE-GM (ODE-RNN Enc.), its no-fine-tuning variant, and L-ODE with post-hoc GM. Similarly, L-ODE-GM (RNN Enc.) and RNN-VAE-GM use the same RNN encoder architecture, but differ in their decoders.

\begin{table}[htbp]
    \centering
    \caption{\textbf{Hyperparameter summary of model configurations across benchmarks.}
    Neural network architectures are specified by network type and hidden-layer sizes, e.g., MLP [64, 64] denotes a two-hidden-layer multilayer perceptron with 64 units per layer. PT and FT denote pretraining and fine-tuning, respectively. Epoch counts indicate the maximum configured values, subject to early stopping.}
    \resizebox{\textwidth}{!}{%
        \begin{tabular}{c|l|ccc}
        \toprule
        & Hyperparameter & Periodic & Swimmer & Vowels \\
        \midrule

        \multirow{7}{*}{Shared}
        & Optimizer
        & \multicolumn{3}{c}{Adamax} \\
        & Batch size
        & \multicolumn{3}{c}{128} \\
        & Weight decay
        & \multicolumn{3}{c}{0} \\
        & Latent dimension
        & 32 & \multicolumn{2}{c}{64} \\
        & Number of clusters ($K$)
        & 2 & 4 & 9 \\
        & Validation interval (epochs)
        & \multicolumn{3}{c}{20} \\
        & Early stopping patience (validation checks)
        & \multicolumn{3}{c}{10} \\
        \midrule

        \multirow{4}{*}{ODE-RNN encoder}
        & Recognition state dimension
        & 32 & 64 & 32 \\
        & Recognition ODE arch.
        & MLP [64] & MLP [128, 128] & MLP [32] \\
        & GRU update gate arch.
        & MLP [32] & MLP [64] & MLP [32] \\
        & Posterior arch.
        & MLP [32] & MLP [64] & MLP [32] \\
        \midrule

        \multirow{2}{*}{RNN encoder}
        & Encoder arch.
        & GRU [32] & GRU [64] & GRU [32] \\
        & Posterior arch.
        & MLP [32] & MLP [64] & MLP [32] \\
        \midrule

        \multirow{4}{*}{Decoder}
        & Latent ODE arch.
        & MLP [64] & MLP [128, 128] & MLP [32] \\
        & RNN decoder arch. (RNN-VAE-GM)
        & GRU [32] & \multicolumn{2}{c}{GRU [64]} \\
        & Emission arch.
        & MLP [64] & \multicolumn{2}{c}{MLP [128]} \\
        & ODE solver
        & \multicolumn{3}{c}{RK4} \\
        \midrule

        \multirow{5}{*}{Mixture-prior models}
        & PT epochs
        & 200 & \multicolumn{2}{c}{500} \\
        & FT epochs (ODE-RNN encoder)
        & 500 & \multicolumn{2}{c}{1000} \\
        & FT epochs (RNN encoder / RNN-VAE-GM)
        & 500 & 1500 & 1000 \\
        & Learning rate (PT / FT)
        & \multicolumn{3}{c}{$10^{-2}$ / $10^{-3}$} \\
        & KL coefficient (PT / FT)
        & \multicolumn{3}{c}{0 / 1} \\
        \midrule

        \multirow{3}{*}{Post-hoc GM}
        & Training epochs
        & 700 & 2000 & 1500 \\
        & Learning rate
        & \multicolumn{3}{c}{$10^{-3}$} \\
        & KL coefficient
        & \multicolumn{3}{c}{1} \\

        \bottomrule
        \end{tabular}%
    }
    \label{tab:app_hyperparameters}
\end{table}

For the ODE-RNN encoder, the recognition state dimension specifies the hidden state evolved by the recognition ODE, while the GRU update and posterior networks are parameterized by MLPs. The RNN encoder uses a GRU followed by an MLP to infer the posterior distribution over the initial latent state. All ODE-based models use the fourth-order Runge--Kutta (RK4) solver, whereas RNN-VAE-GM employs a GRU decoder. The emission network maps the decoded latent states to the parameters of the observation distribution.

The mixture-prior models are first pretrained with the reconstruction objective (KL coefficient $=0$), followed by GMM initialization and joint VLB fine-tuning (KL coefficient $=1$). The no-FT variant uses the same pretrained architecture and GMM initialization as L-ODE-GM (ODE-RNN Enc.) but omits subsequent fine-tuning. In contrast, L-ODE with post-hoc GM is trained using a standard Gaussian prior (KL coefficient $=1$), after which a GMM is fitted to the learned initial latent representations without further fine-tuning. Pretraining and fine-tuning checkpoints are selected using validation MSE and negative VLB, respectively, while the post-hoc GM baseline uses negative VLB during training.

\clearpage

\section{Supplementary figures}

This section provides additional trajectory reconstructions and latent cluster visualizations for the five model configurations evaluated in Section~\ref{sec:experiments}. The figures complement the main experimental results by comparing the learned representations across clustering, interpolation, and extrapolation tasks. For the trajectory reconstruction and latent clustering figures, the model configurations are arranged from top to bottom as L-ODE-GM (ODE-RNN Enc.), L-ODE-GM (RNN Enc.), RNN-VAE-GM, L-ODE-GM (ODE-RNN Enc., no FT), and L-ODE (ODE-RNN Enc.) + post-hoc GM.

\subsection{Periodic}
\label{appsubsec:periodic}

\begin{figure}[htbp]
    \centering
    \includegraphics[width=\textwidth]{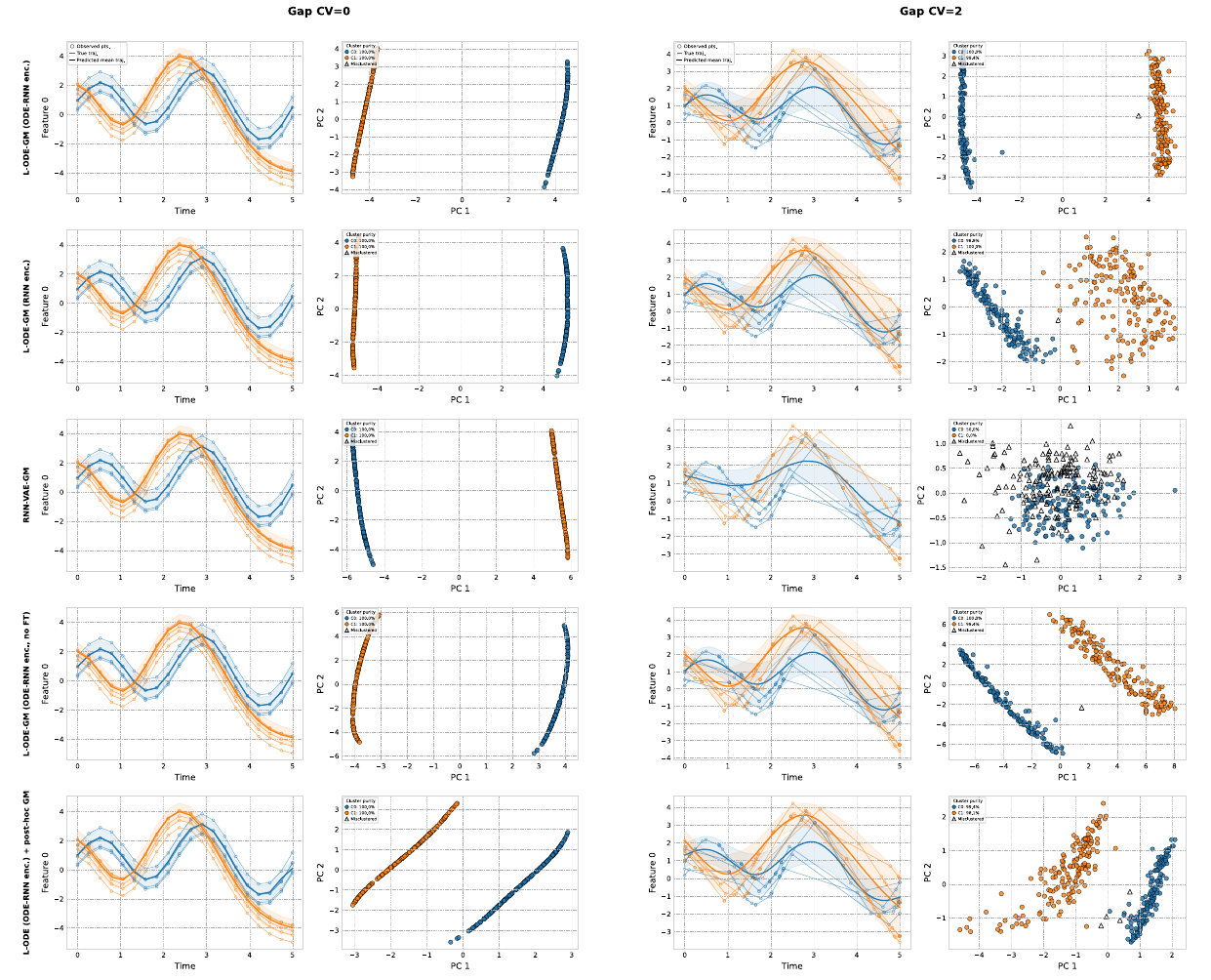}
    \caption{\textbf{Trajectory reconstruction and latent clustering on Periodic: Clustering task.}
    Comparison of reconstructed trajectories and latent cluster representations across the five model configurations. The left and right groups correspond to regular (Gap CV $=0$) and irregular (Gap CV $=2$) temporal sampling, respectively. Within each group, trajectory reconstructions (feature 0) and PCA projections of the inferred initial latent states are shown. No additional observation noise is applied.}
    \label{fig:app_traj_latent_cluster_periodic}
\end{figure}

\begin{figure}[htbp]
    \centering
    \includegraphics[width=\textwidth]{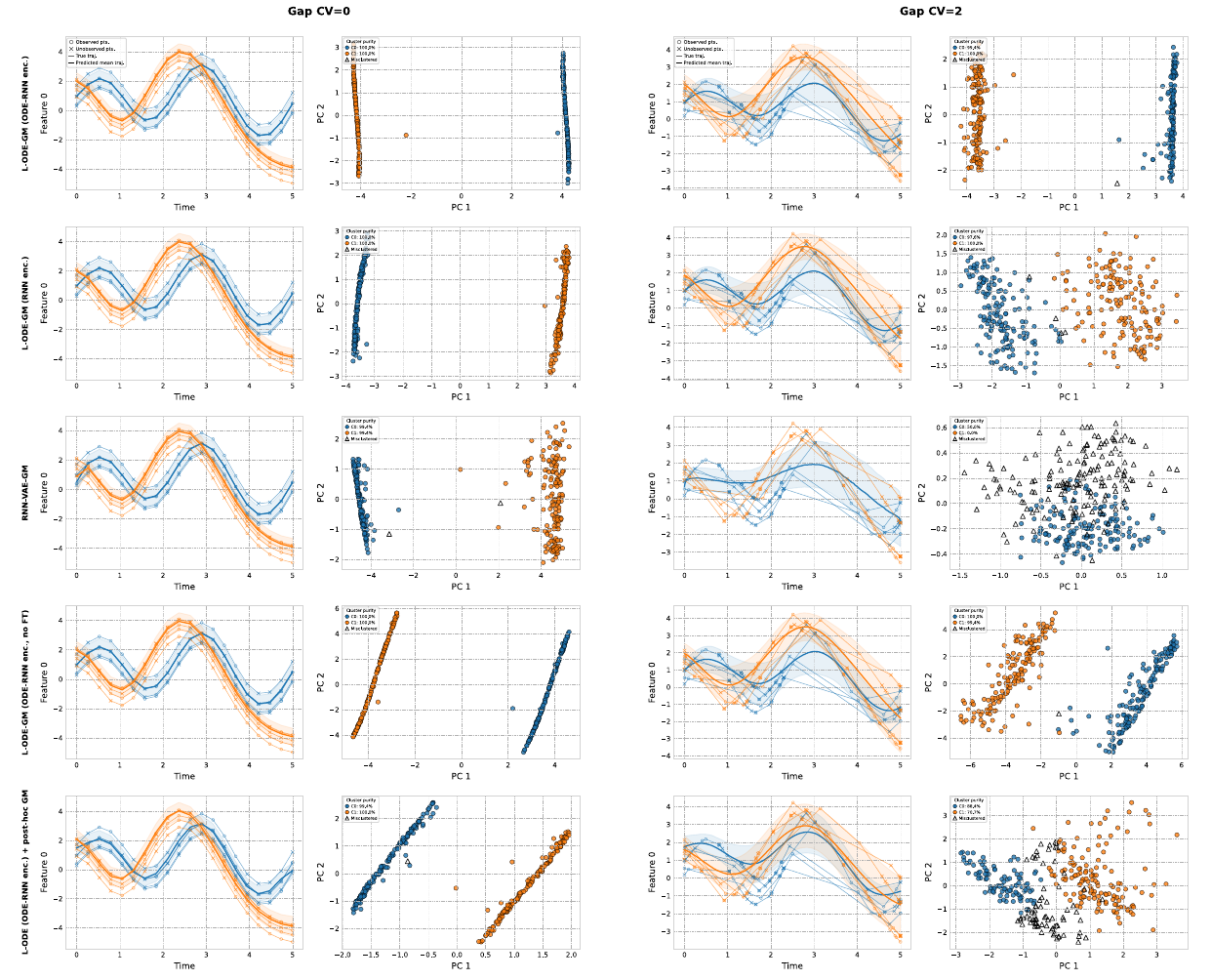}
    \caption{\textbf{Trajectory reconstruction and latent clustering on Periodic: Interpolation task.}
    Comparison of reconstructed trajectories and latent cluster representations across the five model configurations, using 50\% of observation time points as the encoder input. The left and right groups correspond to regular (Gap CV $=0$) and irregular (Gap CV $=2$) temporal sampling, respectively. Within each group, trajectory reconstructions (feature 0) and PCA projections of the inferred initial latent states are shown. No additional observation noise is applied.}
    \label{fig:app_traj_latent_interp_periodic}
\end{figure}

\begin{figure}[htbp]
    \centering
    \includegraphics[width=\textwidth]{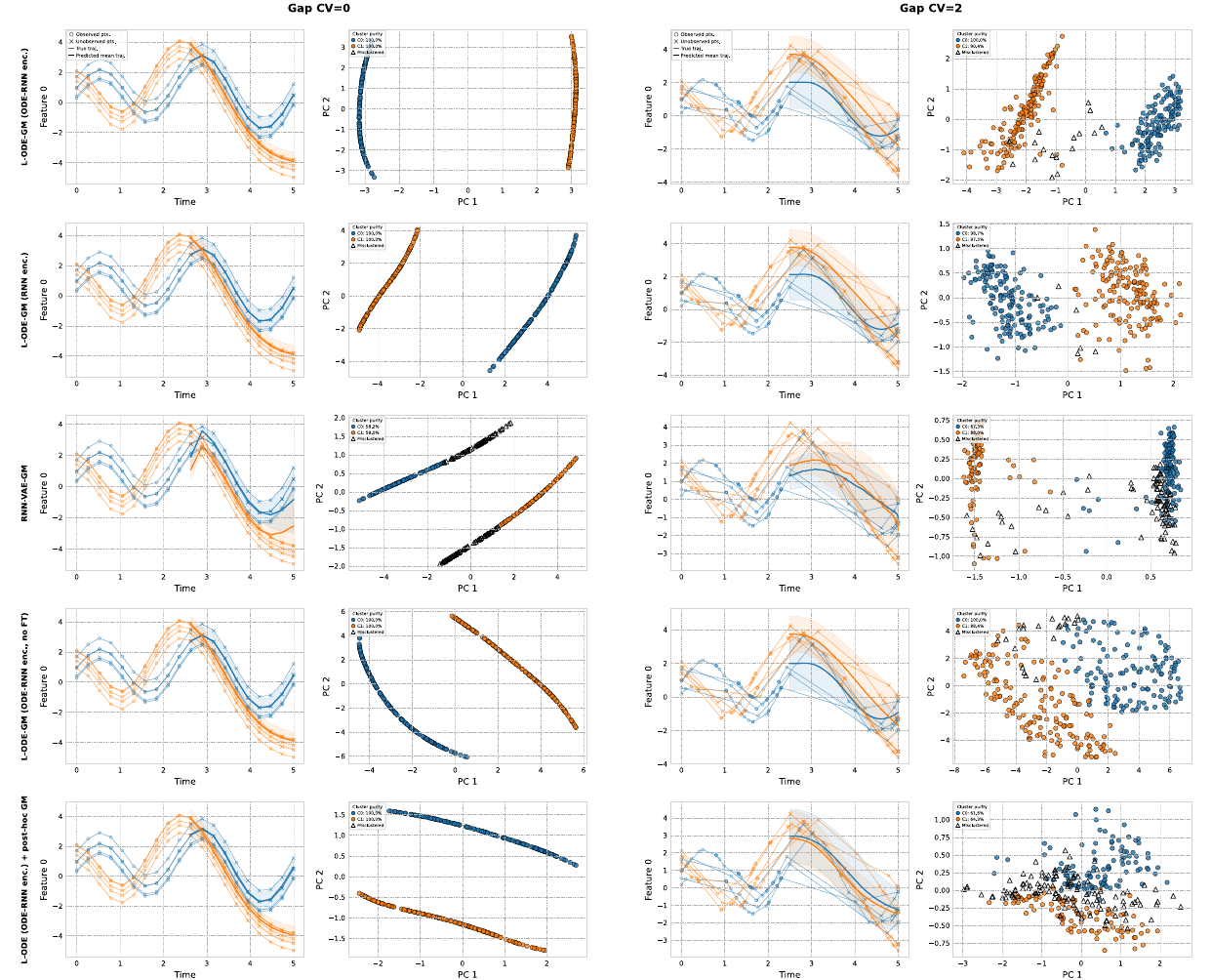}
    \caption{\textbf{Trajectory reconstruction and latent clustering on Periodic: Extrapolation task.}
    Comparison of reconstructed trajectories and latent cluster representations across the five model configurations, using the initial 50\% of the shortest trajectory duration as the observed context. The left and right groups correspond to regular (Gap CV $=0$) and irregular (Gap CV $=2$) temporal sampling, respectively. Within each group, trajectory reconstructions (feature 0) and PCA projections of the inferred initial latent states are shown. No additional observation noise is applied.}
    \label{fig:app_traj_latent_extrap_periodic}
\end{figure}

\clearpage
\subsection{Swimmer}
\label{appsubsec:swimmer}

\begin{figure}[htbp]
    \centering
    \includegraphics[width=\textwidth]{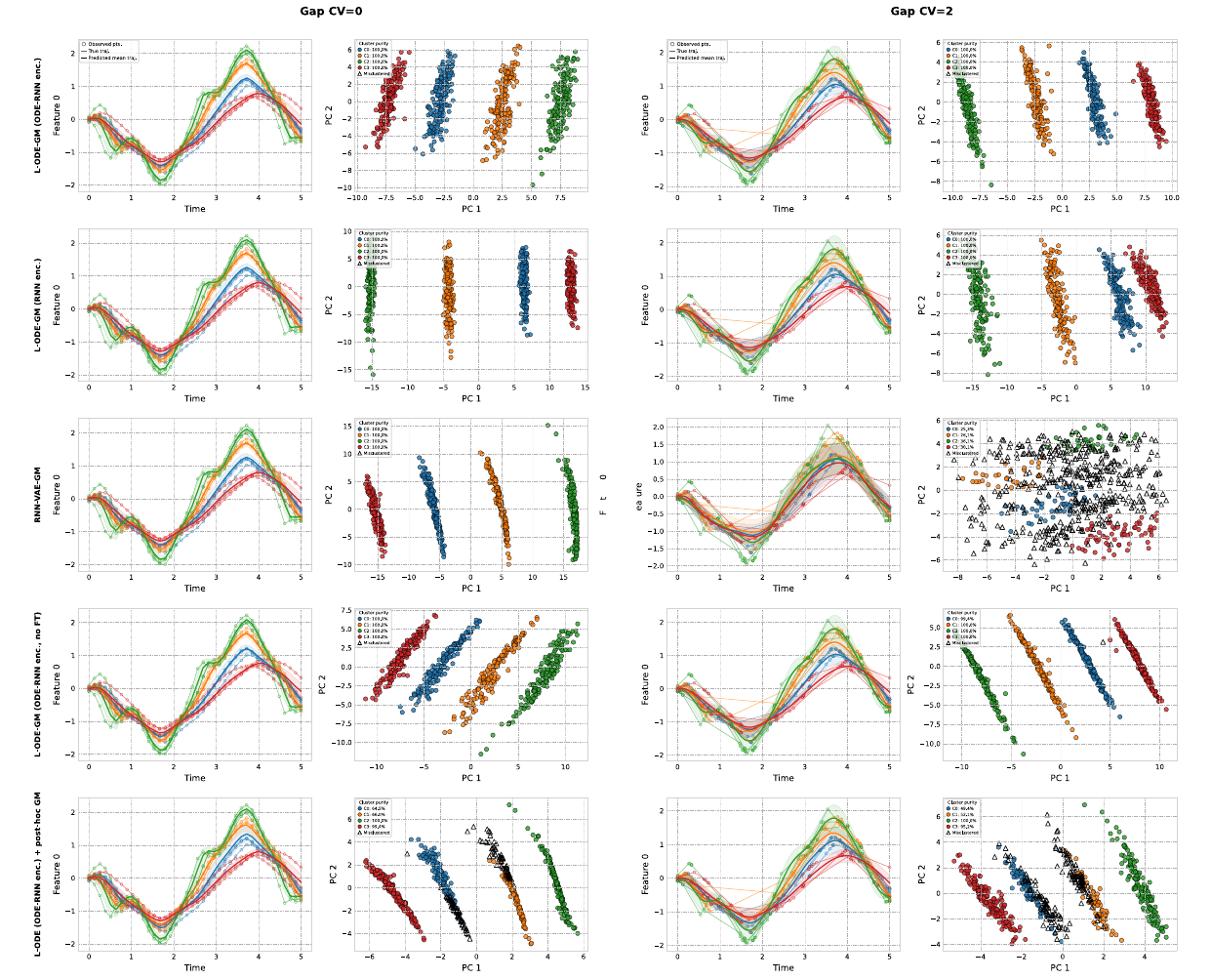}
    \caption{\textbf{Trajectory reconstruction and latent clustering on Swimmer: Clustering task.}
    Comparison of reconstructed locomotion trajectories and latent cluster representations across the five model configurations. The left and right groups correspond to regular (Gap CV $=0$) and irregular (Gap CV $=2$) temporal sampling, respectively. Within each group, trajectory reconstructions (feature 0) and PCA projections of the inferred initial latent states are shown. No additional observation noise is applied.}
    \label{fig:app_traj_latent_cluster_swimmer}
\end{figure}

\begin{figure}[htbp]
    \centering
    \includegraphics[width=\textwidth]{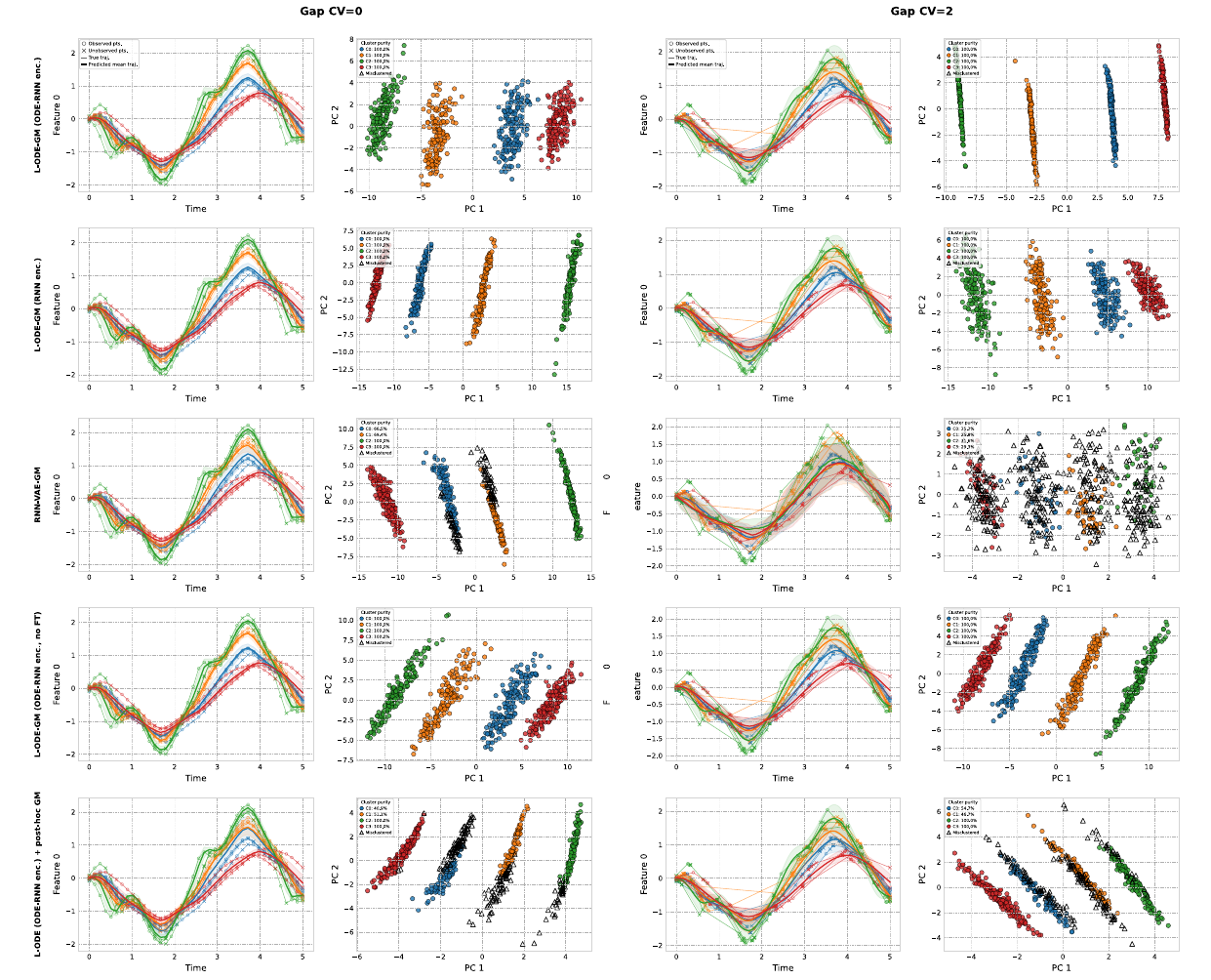}
    \caption{\textbf{Trajectory reconstruction and latent clustering on Swimmer: Interpolation task.}
    Comparison of reconstructed locomotion trajectories and latent cluster representations across the five model configurations, using 50\% of observation time points as the encoder input. The left and right groups correspond to regular (Gap CV $=0$) and irregular (Gap CV $=2$) temporal sampling, respectively. Within each group, trajectory reconstructions (feature 0) and PCA projections of the inferred initial latent states are shown. No additional observation noise is applied.}
    \label{fig:app_traj_latent_interp_swimmer}
\end{figure}

\begin{figure}[htbp]
    \centering
    \includegraphics[width=\textwidth]{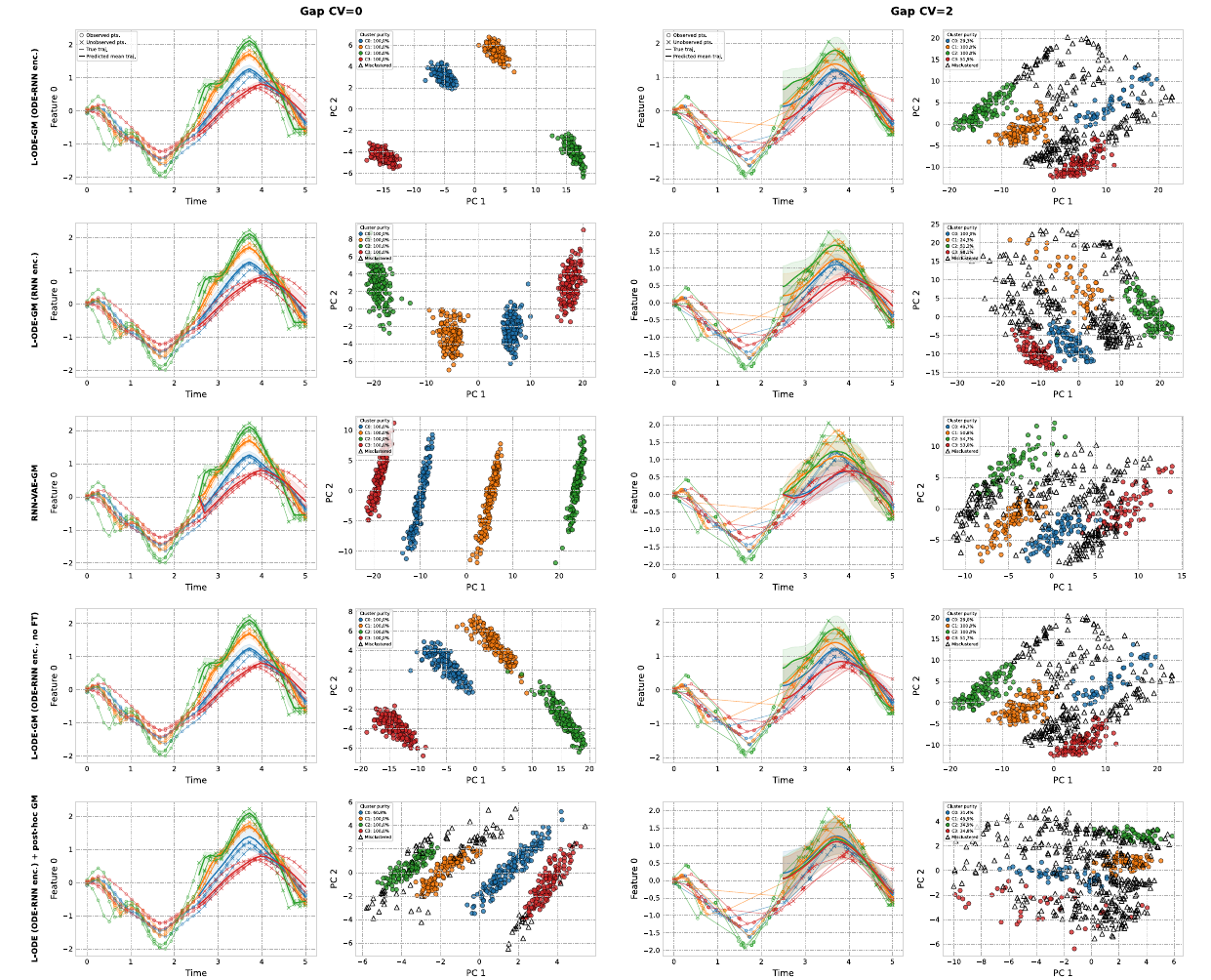}
    \caption{\textbf{Trajectory reconstruction and latent clustering on Swimmer: Extrapolation task.}
    Comparison of reconstructed locomotion trajectories and latent cluster representations across the five model configurations, using the initial 50\% of the shortest trajectory duration as the observed context. The left and right groups correspond to regular (Gap CV $=0$) and irregular (Gap CV $=2$) temporal sampling, respectively. Within each group, trajectory reconstructions (feature 0) and PCA projections of the inferred initial latent states are shown. No additional observation noise is applied.}
    \label{fig:app_traj_latent_extrap_swimmer}
\end{figure}

\begin{figure}[h]
    \centering
    \includegraphics[width=\textwidth]{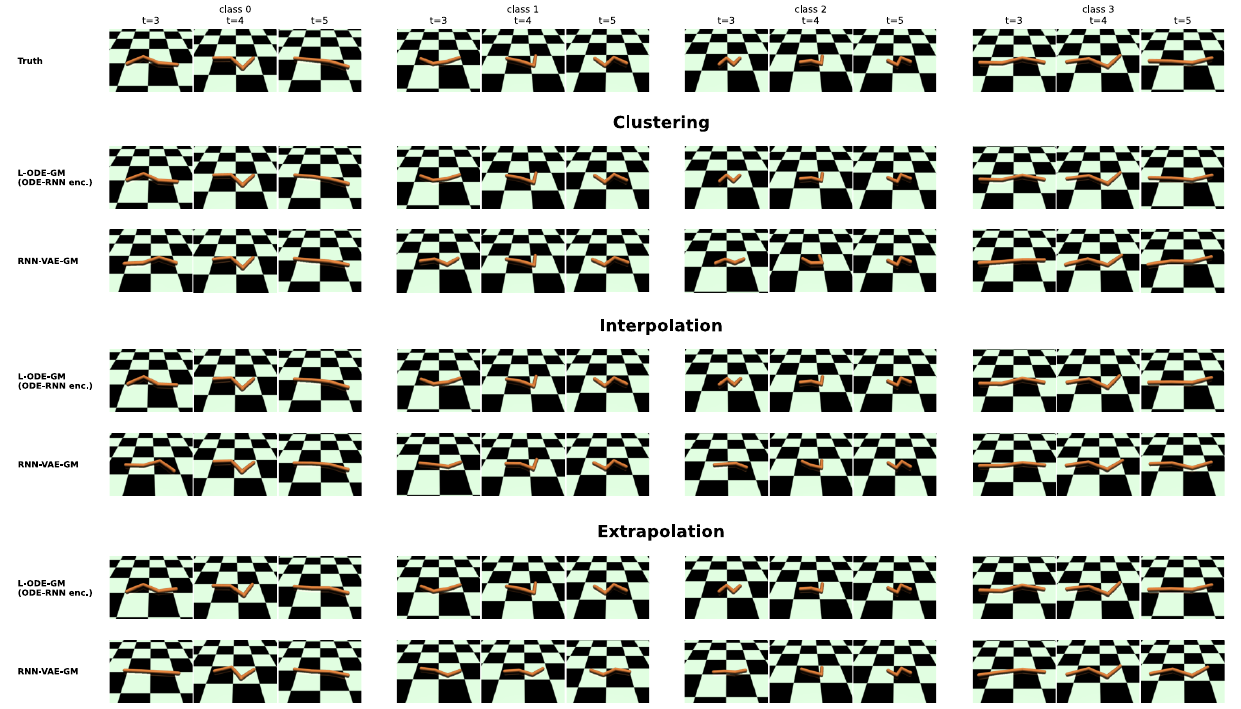}
    \caption{\textbf{Reconstructed Swimmer dynamics across learning tasks.}
    Snapshots of the three-link swimmer at selected timestamps ($t=3,4,5$) for the four locomotion classes. The top row shows the ground-truth swimmer configurations, while the subsequent rows compare reconstructions from L-ODE-GM with an ODE-RNN encoder and RNN-VAE-GM across clustering, interpolation, and extrapolation tasks.}
    \label{fig:app_snapshot_swimmer}
\end{figure}

\subsection{Vowels}
\label{appsubsec:vowels}

\begin{figure}[H]
    \centering
    \includegraphics[width=\textwidth]{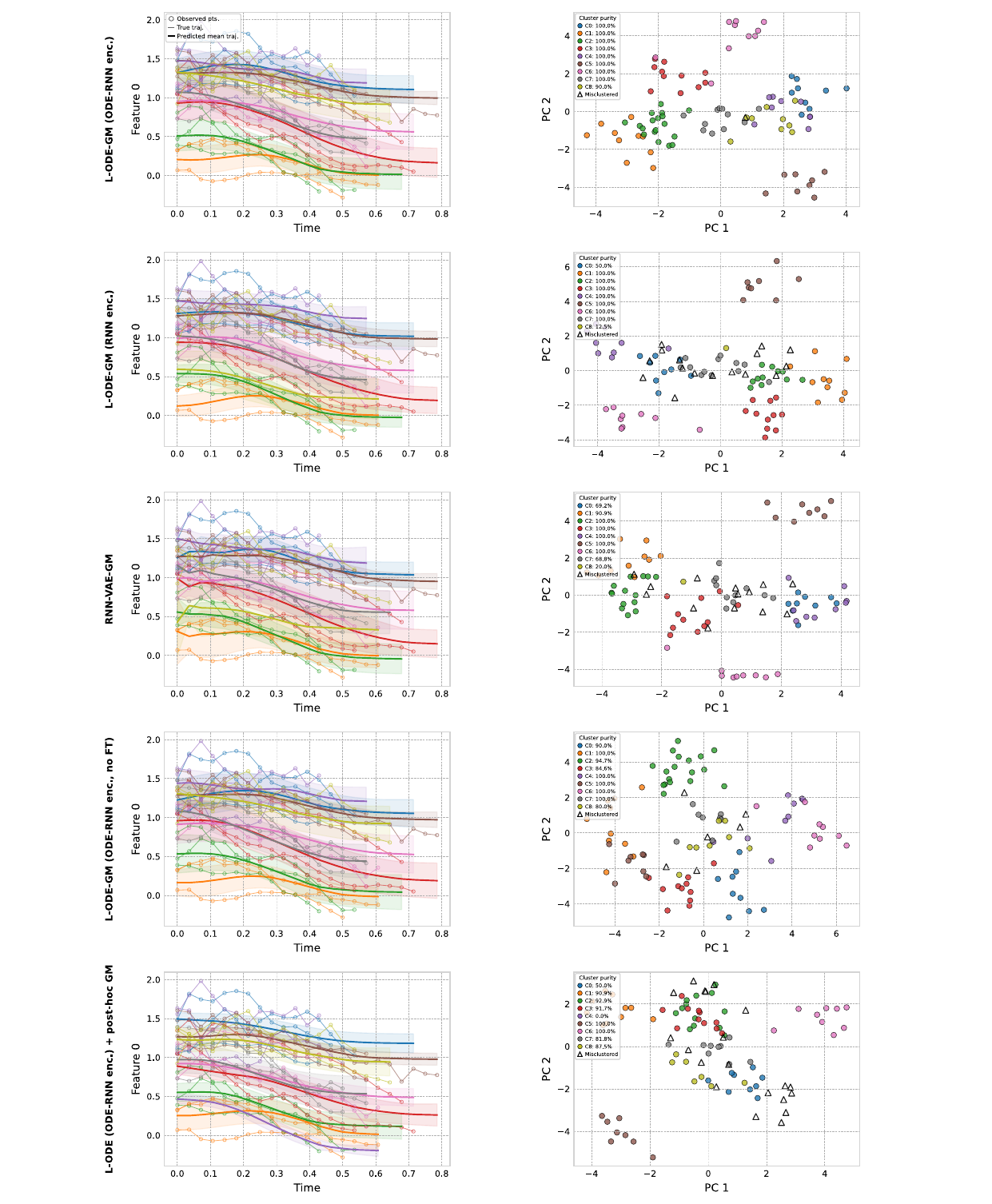}
    \caption{\textbf{Trajectory reconstruction and latent clustering on Japanese Vowels: Clustering task.}
    Comparison of reconstructed speech-feature sequences and latent cluster representations across the five model configurations. Each row corresponds to a different model, showing trajectory reconstructions (feature 0) on the left and PCA projections of the inferred initial latent states on the right. The dataset comprises nine speaker classes with variable-length sequences.}
    \label{fig:app_traj_latent_cluster_vowels}
\end{figure}

\begin{figure}[htbp]
    \centering
    \includegraphics[width=\textwidth]{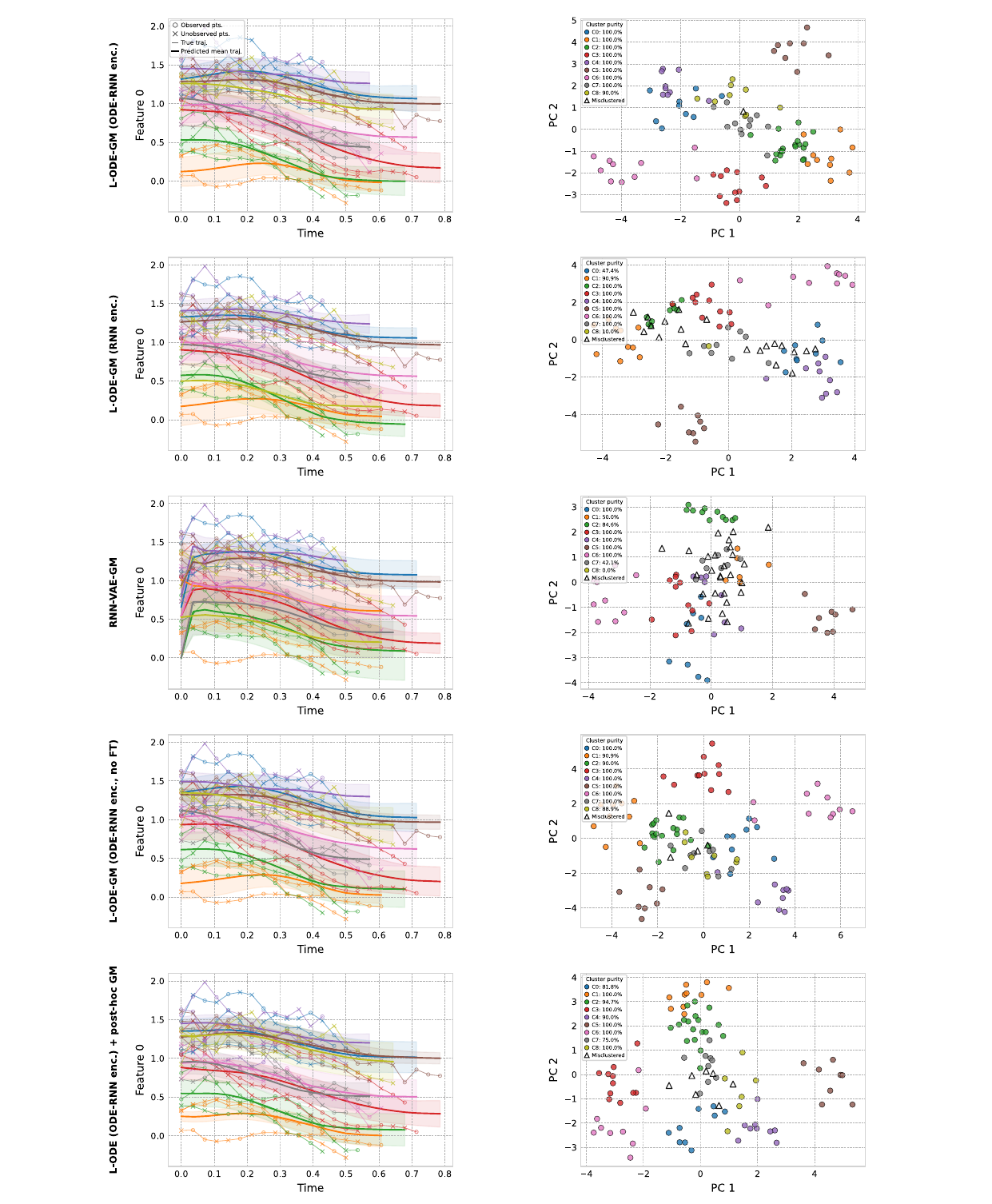}
    \caption{\textbf{Trajectory reconstruction and latent clustering on Japanese Vowels: Interpolation task.}
    Comparison of reconstructed speech-feature sequences and latent cluster representations across the five model configurations, using 50\% of observation time points as the encoder input. Each row corresponds to a different model, showing trajectory reconstructions (feature 0) on the left and PCA projections of the inferred initial latent states on the right.}
    \label{fig:app_traj_latent_interp_vowels}
\end{figure}

\begin{figure}[htbp]
    \centering
    \includegraphics[width=\textwidth]{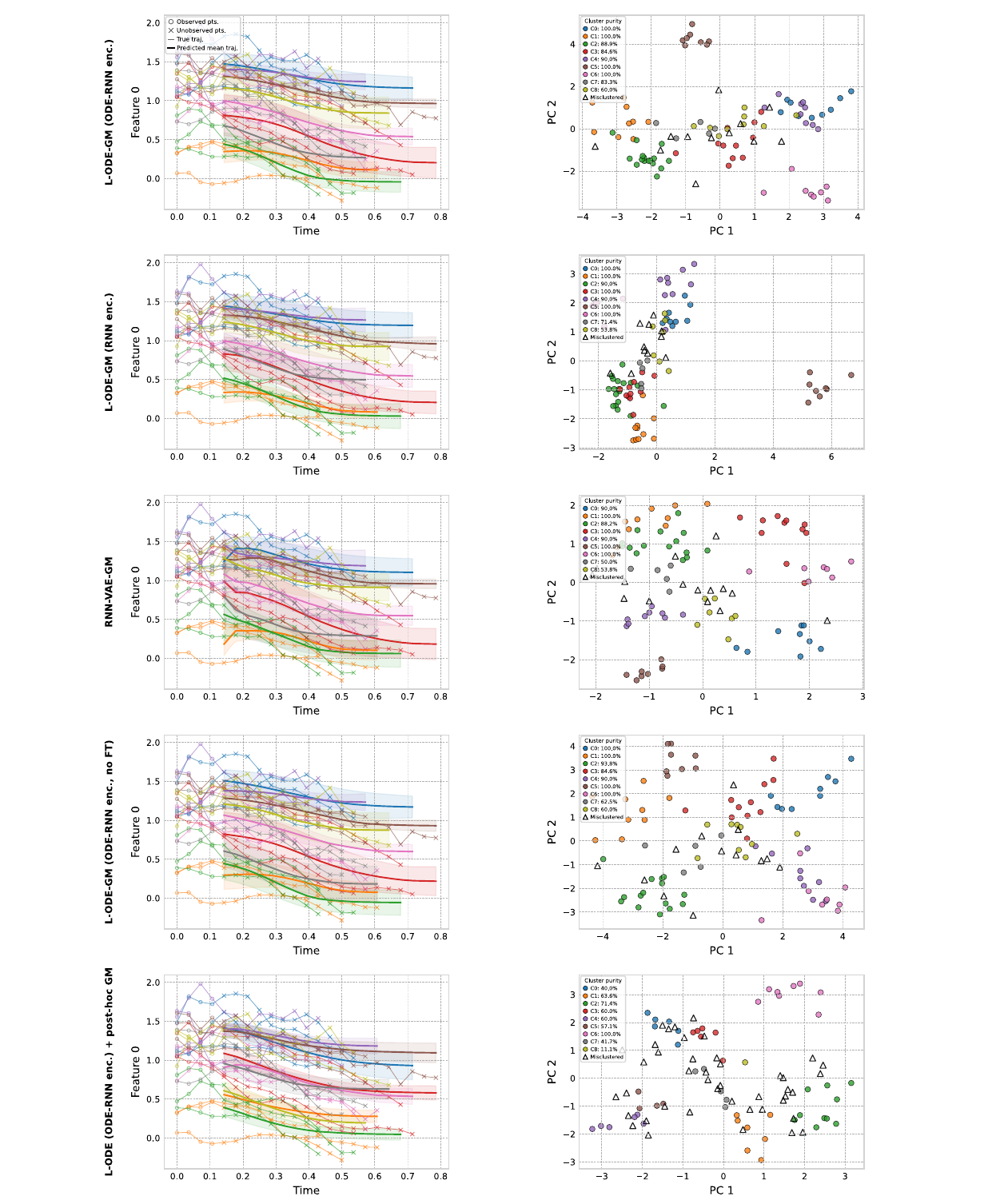}
    \caption{\textbf{Trajectory reconstruction and latent clustering on Japanese Vowels: Extrapolation task.}
    Comparison of reconstructed speech-feature sequences and latent cluster representations across the five model configurations, using the initial 50\% of the shortest trajectory duration as the observed context. Each row corresponds to a different model, showing trajectory reconstructions (feature 0) on the left and PCA projections of the inferred initial latent states on the right.}
    \label{fig:app_traj_latent_extrap_vowels}
\end{figure}

\end{document}